\documentclass{article}

\PassOptionsToPackage{numbers,compress}{natbib}
\usepackage[main, final]{neurips_2026}

\usepackage[utf8]{inputenc}
\usepackage[T1]{fontenc}
\usepackage{microtype}

\usepackage{graphicx}
\usepackage{booktabs}
\usepackage{amsmath,amssymb,amsfonts}
\usepackage{nicefrac}
\usepackage{multirow}
\usepackage{xcolor}
\usepackage{subcaption}
\usepackage{colortbl}
\usepackage{arydshln,hhline}
\usepackage{enumitem}
\usepackage[ruled,linesnumbered]{algorithm2e}
\usepackage{xspace}
\usepackage{placeins}  

\usepackage{url}
\usepackage{hyperref}
\usepackage{cleveref}

\providecommand{\keywords}[1]{}
\providecommand{\eg}{\textit{e.g.}\@\xspace}

\providecommand{\vs}{\textit{vs.}\@\xspace}
\providecommand{\etal}{\textit{et~al.}\@\xspace}

\providecommand{\etc}{\textit{etc.}\@\xspace}

\definecolor{Gray}{gray}{0.85}
\newcolumntype{g}{>{\columncolor{Gray!15}}c}
\newcolumntype{y}{>{\columncolor{yellow!15}}c}

\newcounter{tocmain}
\newcounter{tocsub}[tocmain]
\renewcommand{\thetocmain}{\Alph{tocmain}}
\renewcommand{\thetocsub}{\thetocmain.\arabic{tocsub}}
\newcommand{\TOCMain}[2]{%
  \refstepcounter{tocmain}%
  \setcounter{tocsub}{0}%
  \noindent\hyperref[#1]{\textcolor{black}{\textbf{\thetocmain. #2}}} \dotfill \hyperref[#1]{\textcolor{black}{p.\pageref{#1}}} \\
}
\newcommand{\TOCSub}[2]{%
  \refstepcounter{tocsub}%
  \noindent\hspace*{1.5em}\hyperref[#1]{\textcolor{black}{\thetocsub\ #2}} \dotfill \hyperref[#1]{\textcolor{black}{p.\pageref{#1}}} \\
}
\newcommand{\TOCNew}{\vspace{0.1em}}

\title{Training-Free Open World Object Detection}

\author{%
  Jun-Woo Heo \\
  Korea University \\
  \texttt{dinleo11@korea.ac.kr} \\
  \And
  Chang-Sik Woo \\
  Korea University \\
  \texttt{jasoncswoo@gmail.com} \\
  \And
  Gyeong-Moon Park\thanks{Corresponding author.} \\
  Korea University \\
  \texttt{gm-park@korea.ac.kr} \\
}

\begin{document}

\maketitle

\begin{abstract}
Open World Object Detection (OWOD) requires a detector to recognize known categories, detect unknown objects, and incrementally learn new classes.
Recent work such as OW-OVD adapts a pre-trained Vision-Language Object Detector (VLOD) to OWOD through fine-tuning.
However, this approach demands costly backpropagation and often degrades the detector's own zero-shot performance on known categories, calling into question whether training is necessary.
In this paper, we propose \textbf{CAVE} (\textbf{C}lustering in \textbf{A}ttribute-\textbf{V}isual \textbf{E}mbedding space), a training-free framework that adapts a VLOD to OWOD without any parameter updates.
From a single forward pass, CAVE collects visual and attribute statistics for each class via von Mises-Fisher-based clustering, along with attribute co-occurrence patterns, without any gradient computation.
At inference, for known-class detection, CAVE fuses the original VLOD's text-based scores with the \textbf{MAS} (\textbf{M}ixture-\textbf{A}ggregate \textbf{S}core) derived from the collected statistics, while for unknown discovery, it uses the \textbf{AOS} (\textbf{A}ttribute \textbf{O}bjectness \textbf{S}core), which combines superclass responses with attribute co-occurrence patterns.
Experiments on M-OWODB show that CAVE outperforms OW-OVD (+16.2 known-class mAP at Task~4 and +28.0 average unknown recall), while surpassing the zero-shot VLOD across all incremental tasks (+1.3 known-class mAP at Task~4).
\end{abstract}

%
\section{Introduction}
\label{sec:intro}

\begin{figure}[t]
\centering
\begin{subfigure}[t]{0.52\textwidth}
\centering
\includegraphics[width=\linewidth]{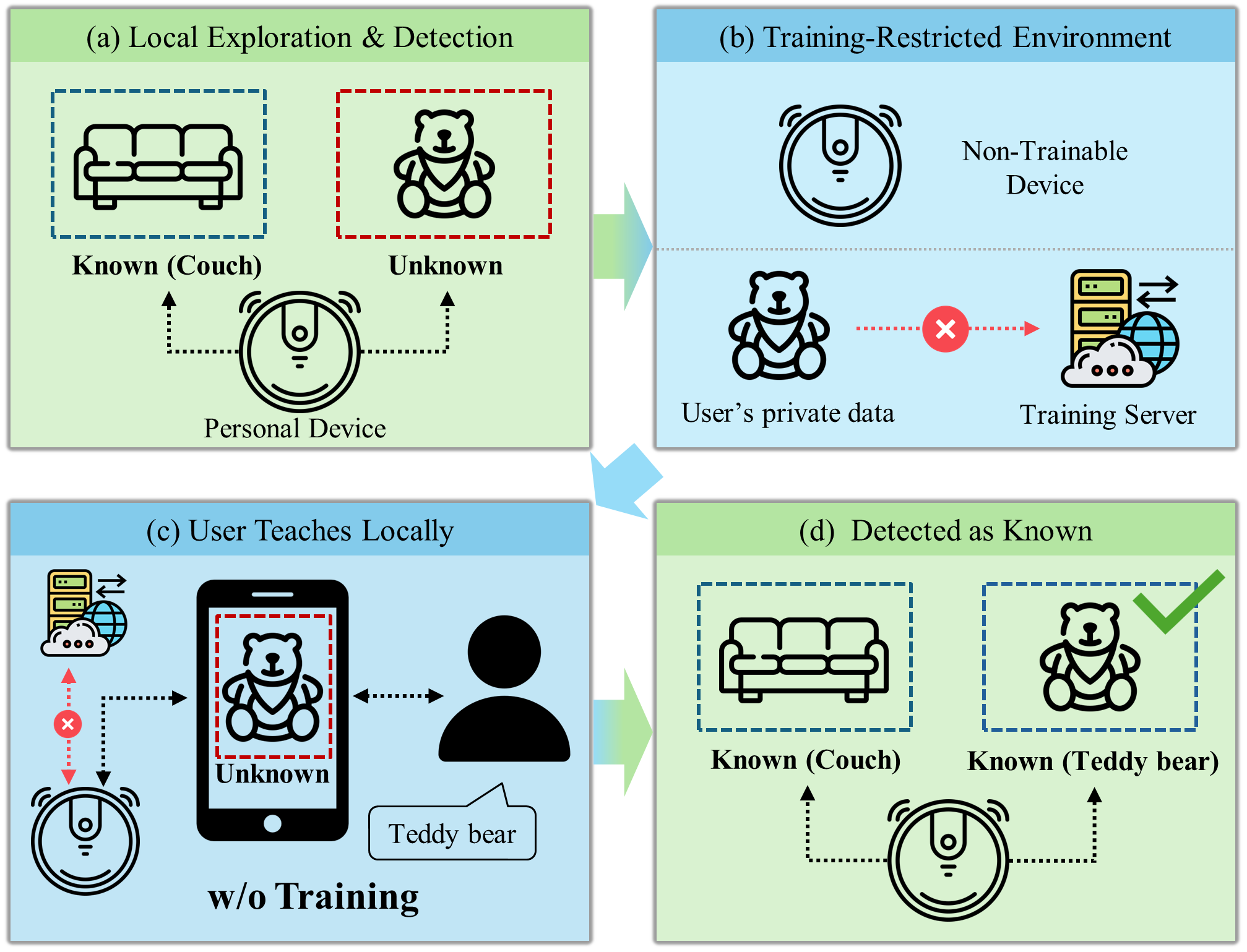}
\caption{Real-world scenario for training-free OWOD.}
\label{fig:motive_a}
\end{subfigure}
\hfill
\begin{subfigure}[t]{0.45\textwidth}
\centering
\includegraphics[width=\linewidth]{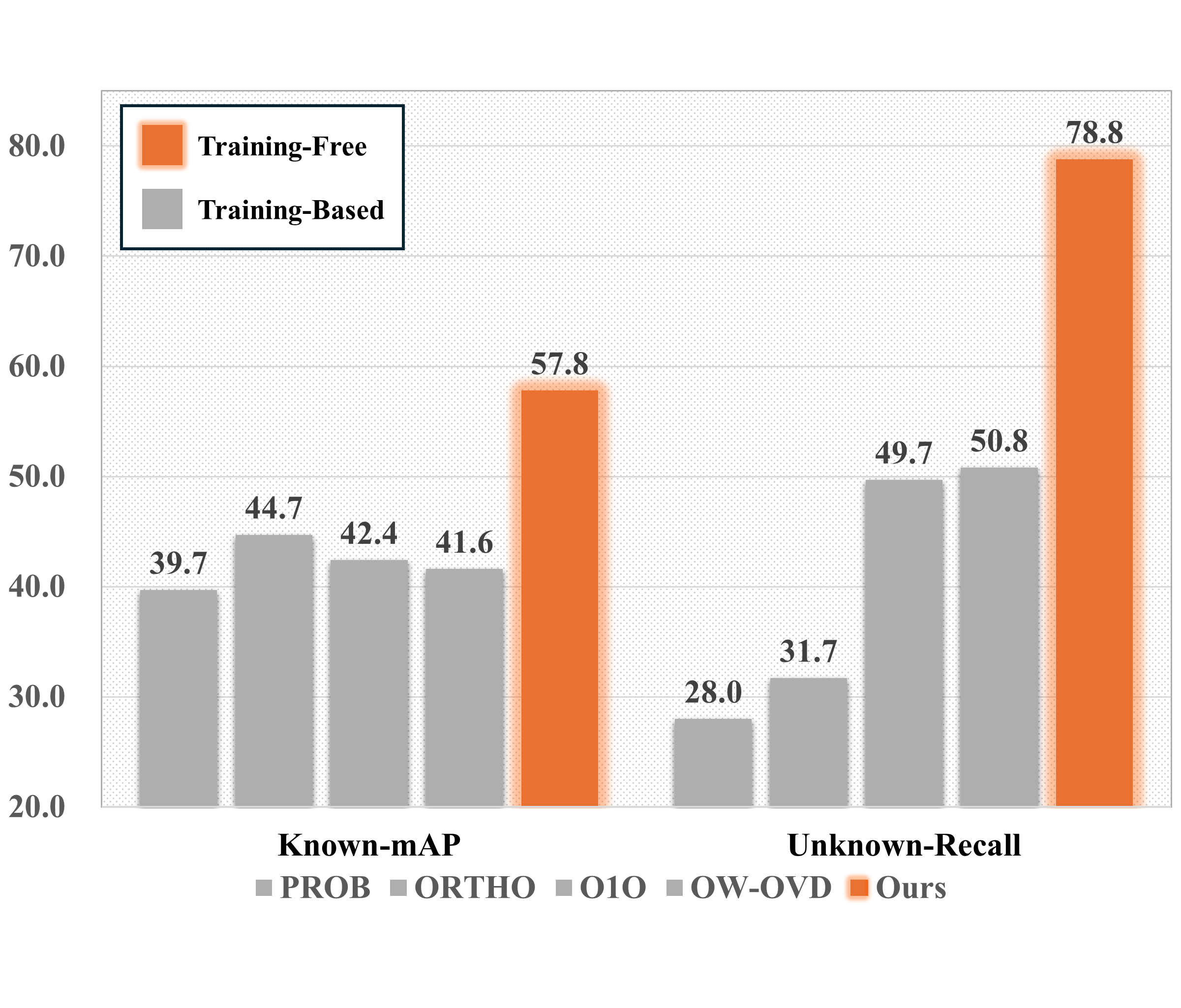}
\caption{Performance comparison on M-OWODB.}
\label{fig:motive_b}
\end{subfigure}
\caption{(a)~A personal device detects known and unknown objects, but fine-tuning is infeasible due to device constraints and data privacy. When the user provides labels locally, previously unknown objects are recognized under the new labels without any training. Green and blue panels denote inference and adaptation stages, respectively.
(b)~Performance comparison with training-based OWOD methods on M-OWODB. Known-mAP denotes Task~4 mAP over all 80 classes; Unknown-Recall denotes the Task~1--3 average.}
\label{fig:motive}
\end{figure}

Traditional object detectors assume a \emph{closed set} of categories defined at training time, fundamentally at odds with real-world deployment where novel objects emerge continuously.
Open World Object Detection (OWOD)~\cite{ore} addresses this by requiring detectors to recognize known classes, proactively identify \emph{unknown} objects, and incrementally learn newly labeled categories without forgetting~\cite{owdetr,prob,cat,orth,ilod,faster_ilod}.
However, existing OWOD methods train from scratch, forgoing large-scale vision-language pre-training and lacking zero-shot generalization to unseen categories.
Open Vocabulary Detection (OVD)~\cite{yoloworld,gdino} takes a complementary approach, using Vision-Language Models (VLMs) such as CLIP~\cite{clip} for zero-shot detection of arbitrary categories via natural language, yet OVD detectors cannot actively discover objects outside the given prompt vocabulary.
OW-OVD~\cite{owovd} bridges this gap by adapting a pre-trained Vision-Language Object Detector (VLOD), YOLO-World~\cite{yoloworld}, to the OWOD task.
Treating OWOD as a downstream task of the VLOD, OW-OVD fine-tunes prompt embeddings while incorporating LLM-generated attributes for unknown prediction.

In practice, however, many real-world deployment scenarios make such fine-tuning infeasible.
As illustrated in Fig.~\ref{fig:motive_a}, consider a robotic vacuum equipped with a pre-trained VLOD that explores a home environment, detecting known objects but inevitably encountering unknown ones.
Edge devices such as FPGAs employ quantized, hard-coded parameters that preclude gradient computation~\cite{foa}, and privacy-sensitive applications prohibit uploading personal data to remote servers for retraining.
Ideally, the user would simply provide labels, and the device would adapt locally without any gradient-based training to recognize both previously known and newly taught objects.
This demand for \emph{training-free} adaptation arises wherever on-device retraining is impractical, such as autonomous vehicles or mission-critical drones in disconnected environments.

OW-OVD falls short in these scenarios.
Although it builds upon YOLO-World, a detector designed for efficient edge deployment, its reliance on backpropagation makes it difficult to apply in the same edge environments the base model targets.
Moreover, tuning the VLOD to acquire open-world capability substantially degrades its known-class performance relative to the zero-shot baseline: on M-OWODB Task~1, YOLO-World achieves 74.7 mAP in zero-shot mode, whereas OW-OVD obtains only 69.4 mAP after prompt tuning --- a gap of 5.3 points that widens in later tasks (Task~4: 56.5 \vs 41.6).
This raises a fundamental question: \emph{is training necessary to equip a VLOD with open-world detection capability, when the frozen model already possesses superior recognition capability?}

Prior training-free work has addressed such scenarios in classification~\cite{tipadapter,foa} and OOD detection~\cite{setar}, adapting to a task under the given supervision within a short wall-clock time and without any gradient updates, yet no prior method has tackled OWOD in this regime.
To address this, we propose \textbf{CAVE} (\textbf{C}lustering in \textbf{A}ttribute-\textbf{V}isual \textbf{E}mbedding space), the first training-free framework for OWOD.
In line with these works, CAVE adapts under the given supervision in a single forward pass, without backpropagation, parameter updates, or optimizer state.
Although a pre-trained VLOD encodes powerful visual-semantic representations, its text embeddings alone may fail to capture the diverse visual and semantic characteristics specific to the target deployment.
We supply this missing knowledge through two complementary signals.
For known-class detection, we construct a unified visual-attribute embedding for each object and perform DP-vMF-means clustering~\cite{dpvmf,vmf_banerjee} to build multiple prototypes per class that capture intra-class visual and semantic diversity, complementing the VLOD's original text-based score via \textbf{MAS} (\textbf{M}ixture-\textbf{A}ggregate \textbf{S}core).
For unknown detection, we collect attribute co-occurrence statistics that capture general object characteristics, and \textbf{AOS} (\textbf{A}ttribute \textbf{O}bjectness \textbf{S}core) leverages both superclass cues and these co-occurrence patterns to discover unknown objects.
As shown in Fig.~\ref{fig:motive_b}, our approach surpasses all existing training-based OWOD methods by a large margin in both known-class mAP and unknown recall.

Our contributions can be summarized as follows:
\begin{itemize}[left=0.5em, itemsep=0pt]
    \item We formulate \emph{training-free OWOD}, a novel scenario for real-world applications where a frozen VLOD is adapted to open-world detection without any parameter updates.
    \item We propose CAVE with MAS, an adaptation framework that captures intra-class diversity through multi-prototype clustering, improving known-class detection.
    \item We introduce AOS, which leverages the VLOD's inherent semantic representations to discover unknown objects more diversely and precisely than existing methods.
    \item Experiments on M-OWODB show that CAVE outperforms OW-OVD by +16.2 known mAP and +28.0 unknown recall, surpassing all existing training-based OWOD methods across all tasks.
\end{itemize}

\section{Related Work}
\label{sec:related}

\paragraph{Open World and Open Vocabulary Detection.}
\label{sec:rw_owod}

OWOD~\cite{ore} requires detectors to recognize known objects, discover unknowns, and incrementally learn new categories.
Subsequent works~\cite{owdetr,prob,cat,orth,deus} have advanced this line of research, but all train detectors from scratch, forgoing the rich representations available in pre-trained VLMs, which have proven effective even for incremental learning~\cite{privilege}.
Related efforts further detect unknown objects without access to source data~\cite{sfuod}.
OVD uses VLMs such as CLIP~\cite{clip} for zero-shot detection via natural language~\cite{yoloworld,gdino}, yet cannot proactively discover objects outside the given vocabulary.
FOMO~\cite{fomo} and OW-OVD~\cite{owovd} bridge these two settings by leveraging mid-level attributes (\eg, color, material, shape)~\cite{lampert_attr,vaw} as auxiliary signals for unknown prediction, but still rely on gradient-based training that degrades zero-shot capability and on LLM-based attribute regeneration whenever new classes appear, limiting deployment on resource-constrained devices.

\paragraph{Training-Free Adaptation via Prototypes.}
\label{sec:rw_tf}

Training-free methods adapt pre-trained models without gradients across classification~\cite{tipadapter,foa}, OOD detection~\cite{setar,line}, segmentation~\cite{proxyclip}, and detection~\cite{shine}, typically via cached exemplars or closed-form operations on frozen weights---\eg, Tip-Adapter's~\cite{tipadapter} key--value cache or SeTAR's~\cite{setar} selective low-rank approximation---rather than gradient updates. These methods, however, target single-task known-class performance and do not address unknown discovery or incremental learning.
A complementary line represents classes through prototypes: Prototypical Networks~\cite{protonet} use mean embeddings, but a single centroid cannot capture intra-class diversity; vMF mixtures~\cite{vmf_banerjee} model directional data on the unit hypersphere, and DP-vMF-means~\cite{dpvmf} further determines the cluster count nonparametrically, while density-based and hierarchical methods~\cite{dbscan,hdbscan,finch} also determine the number of clusters automatically but must keep the raw points in memory.
We unify these directions by adopting DP-vMF-means in a joint visual--attribute space, building multiple prototypes per class that support both known recognition and unknown discovery without gradients.

\section{Clustering in Attribute-Visual Embedding Space}
\label{sec:method}

\begin{figure*}[t]
\centering
\includegraphics[width=\linewidth]{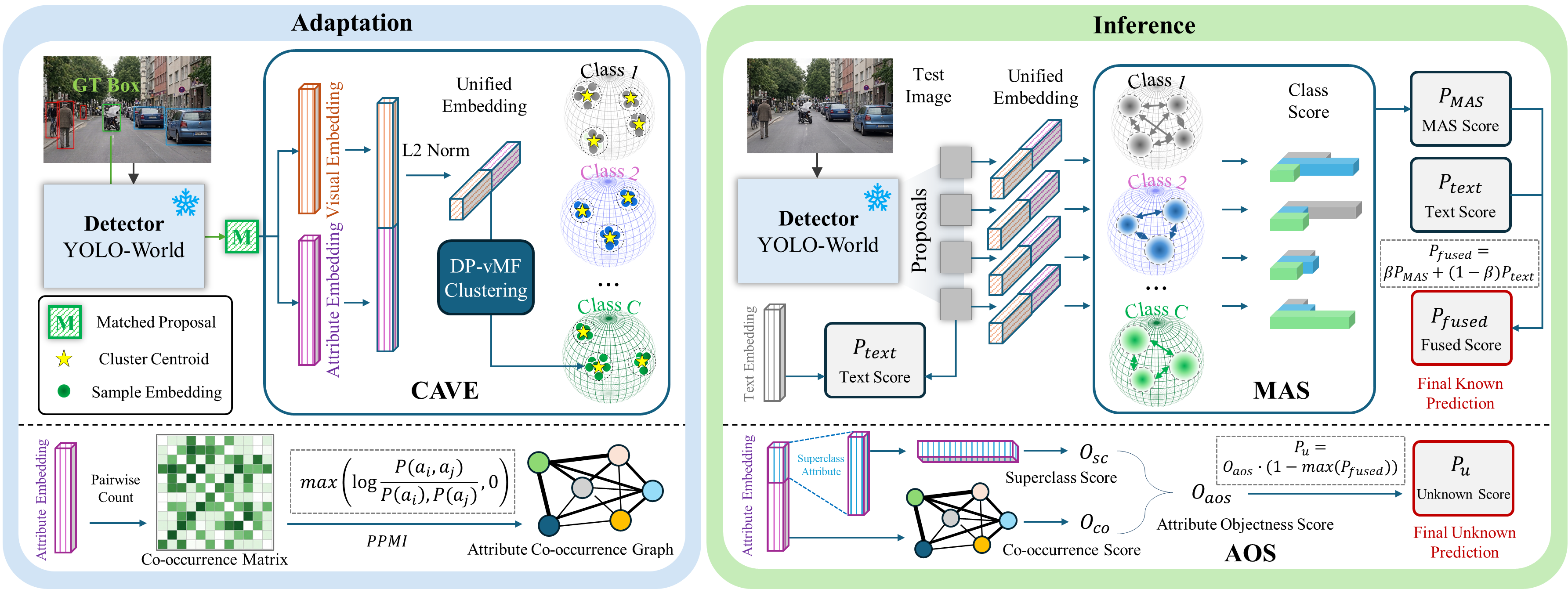}
\caption{Overview of CAVE. \textbf{Left (Adaptation)}: In a single forward pass, GT-matched proposals are encoded into unified visual-attribute embeddings and clustered via DP-vMF-means to form multiple prototypes per class; attribute co-occurrences are accumulated into a co-occurrence graph via PPMI. \textbf{Right (Inference)}: At inference, MAS aggregates $\pi$/$\kappa$-weighted prototype similarities, fused with the text score for known-class detection (top), while AOS derives objectness from superclass and co-occurrence signals, modulated by fused confidence for unknown detection (bottom).}
\label{fig:main}
\end{figure*}

We propose \textbf{CAVE} (\textbf{C}lustering in \textbf{A}ttribute-\textbf{V}isual \textbf{E}mbedding space), a training-free framework that adapts a Vision-Language Object Detector (VLOD) to Open World Object Detection.
CAVE operates in two phases without any parameter updates (Fig.~\ref{fig:main}):
during a single forward pass, it collects per-class multi-prototype statistics and attribute co-occurrence patterns;
at inference, these statistics enhance known-class detection and enable unknown object discovery.

\subsection{Problem Formulation}
\label{sec:formulation}

OWOD~\cite{ore} considers $T$ sequential tasks.
At each task $t$, a labeled set $\mathcal{D}_t = \{(\mathcal{I}_i, \mathcal{Y}_i)\}_{i=1}^{N}$ is available, where each annotation $(c_j, b_j) \in \mathcal{Y}_i$ consists of a class label $c_j \in \mathcal{K}_t$ and a bounding box $b_j = [x_j, y_j, w_j, h_j]$.
The known class set $\mathcal{K}_t$ accumulates classes from all tasks up to and including task $t$, with $C_t = |\mathcal{K}_t|$ classes.
The detector is expected to classify objects of all known classes in $\mathcal{K}_t$ while flagging instances whose class belongs to the open unknown set $\mathcal{U}_t = \{C_t+1, \ldots\}$ as unknown.
When task $t+1$ arrives, a subset $\mathcal{U}' \subset \mathcal{U}_t$ is revealed (i.e., labeled examples for them become available) and absorbed into the known set, $\mathcal{K}_{t+1} = \mathcal{K}_t \cup \mathcal{U}'$, while the unknowns shrink to $\mathcal{U}_{t+1} = \mathcal{U}_t \setminus \mathcal{U}'$.
This cycle of detection and incremental labeling continues across all $T$ tasks.

\subsection{Model and Embedding Construction}
\label{sec:arch}

\paragraph{Base Model.}
\label{sec:base_model}

We adopt YOLO-World~\cite{yoloworld} as the base detector $\mathcal{M}_\theta$, which comprises a visual encoder $f_\text{vis}(\cdot;\theta)$, a text encoder $f_\text{text}(\cdot;\theta)$, and a bounding box head $f_\text{bbox}(\cdot;\theta)$.
Given an input image $\mathcal{I}$, the visual encoder produces $Q$ region proposal embeddings $E_\text{vis}$ (indexed by $q$), while the text encoder maps $C_t = |\mathcal{K}_t|$ known class names into $E_\text{text}^\text{cls}$ in the same $d$-dimensional space:
\begin{equation}
    E_\text{vis} = f_\text{vis}(\mathcal{I}) \in \mathbb{R}^{Q \times d}, \quad
    E_\text{text}^\text{cls} = f_\text{text}(\mathcal{K}_t) \in \mathbb{R}^{C_t \times d}.
    \label{eq:embed}
\end{equation}
Class logits and bounding box predictions are obtained from these embeddings:
\begin{equation}
    z_\text{cls} = \gamma\, \text{BN}(E_\text{vis})\, (\|E_\text{text}^\text{cls}\|_{2})^\top + b \in \mathbb{R}^{Q \times C_t}, \quad
    z_\text{bbox} = f_\text{bbox}(E_\text{vis}) \in \mathbb{R}^{Q \times 4},
    \label{eq:cls_logit}
\end{equation}
where $\|\cdot\|_{2}$ denotes row-wise $\ell_2$ normalization, $\text{BN}(\cdot)$ is the batch normalization of the detection head, and $\gamma$ and $b$ are its learned logit scale and bias.
The base detector outputs a set of detections $\hat{\mathcal{Y}} = \{(\hat{c}_q, \hat{s}_q, \hat{b}_q)\}_{q=1}^{Q}$ by selecting the highest-scoring class after sigmoid activation $\sigma(\cdot)$:
\begin{equation}
    \hat{c}_q = \arg\max_c \, \sigma(z_\text{cls}[q,c]), \quad
    \hat{s}_q = \max_c \, \sigma(z_\text{cls}[q,c]), \quad
    \hat{b}_q = z_\text{bbox}[q].
    \label{eq:prediction}
\end{equation}
In our framework, we keep all parameters $\theta$ frozen, performing no gradient-based updates.

\paragraph{Attribute Embedding.}
\label{sec:attr_embed}

We construct an attribute vocabulary $\mathcal{A}$ of $N_a=512$ words, matching the visual embedding dimension $d=512$ to balance the two modalities. We start from 325 visual properties (\eg, color, material, shape, and texture) sourced from VAW~\cite{vaw}, after removing duplicates and entries that overlap with class names. We then add 23 category-level superclass attributes (\eg, ``animal'', ``food'', and ``furniture''), forming a subset $\mathcal{A}_\text{super} \subset \mathcal{A}$ used later for unknown detection (\cref{sec:aos}). Finally, we augment with 164 descriptive words mined from captions in the GoldG corpus~\cite{glip}, the dataset used to pre-train YOLO-World, for better generalization. The detailed attribute composition is described in Sec.~A of the supplementary.
Analogously to \cref{eq:embed,eq:cls_logit}, the text encoder maps these into text embeddings of attributes and yields attribute logits:
\begin{equation}
    z_\text{att} = \gamma\, \text{BN}(E_\text{vis})\, (\|E_\text{text}^\text{att}\|_{2})^\top + b \in \mathbb{R}^{Q \times N_a}, \quad
    E_\text{text}^\text{att} = f_\text{text}(\mathcal{A}) \in \mathbb{R}^{N_a \times d}.
    \label{eq:att_logit}
\end{equation}
Each entry $z_\text{att}[q, a]$ is the similarity between proposal $q$ and the text embedding of attribute $a$, indicating how strongly the proposal exhibits that attribute (\eg, ``furry'' or ``metallic''). Each row $z_\text{att}[q,:]$ can thus be viewed as a position vector of proposal $q$ in an $N_a$-dimensional attribute space whose axes are the attributes in $\mathcal{A}$.
However, the overall scale of $z_\text{att}[q,:]$ varies across proposals: a large, clearly visible object tends to respond strongly to all attributes, whereas a small or blurred one responds weakly to all of them. What characterizes an object is rather which attributes stand out relative to the others. We therefore normalize each row by its own mean and standard deviation to obtain the attribute embedding $E_\text{att}$:
\begin{equation}
    E_\text{att}[q,:] = \frac{z_\text{att}[q,:] - \mu_q}{\sigma_q + \epsilon} \in \mathbb{R}^{N_a},
    \label{eq:attr_embed}
\end{equation}
where $\mu_q$ and $\sigma_q$ are the mean and standard deviation of $z_\text{att}[q,:]$, and $\epsilon$ ensures numerical stability. Proposals with similar relative attribute patterns are thus mapped to nearly identical $E_\text{att}$ vectors regardless of overall activation magnitude.

\paragraph{Unified Visual-Attribute Embedding.}
\label{sec:unified}

Visual and attribute embeddings capture complementary signals---appearance and semantics, respectively---which we concatenate into a unified embedding:
\begin{equation}
    E_\text{uni} = [E_\text{vis};\, E_\text{att}] \in \mathbb{R}^{Q \times D}, \quad D = d + N_a.
    \label{eq:unified}
\end{equation}
Each row of $E_\text{uni}$ jointly encodes both signals, more discriminatively than either alone.

\subsection{Forward-Pass Statistics}
\label{sec:forward}

During the forward pass, ground-truth box matching identifies foreground proposals and their class assignments.
For each foreground proposal, we collect two types of statistics in a single pass:

\paragraph{DP-vMF-means Multi-Prototype Clustering.}
\label{sec:dpvmf}

Even within the same class, $E_\text{uni}$ exhibits substantial variation (\eg, a sleeping black cat \vs a running white cat).
A single centroid per class cannot faithfully represent these distinct sub-populations, motivating a multi-prototype representation.
Since $E_\text{uni}$ concatenates heterogeneous components ($E_\text{vis}$ and $E_\text{att}$) that differ in scale, we project each row onto the unit hypersphere via $\ell_2$ normalization, factoring out proposal-level activation magnitude:
\begin{equation}
    \mathbf{e}_q = \|E_\text{uni}[q,:]\|_{2} \in \mathbb{R}^{D}.
    \label{eq:uni_proj}
\end{equation}
With each proposal placed as a unit-norm directional point---where cosine similarity reduces to a dot product---we adopt DP-vMF-means~\cite{dpvmf}, a nonparametric vMF-based algorithm~\cite{vmf_banerjee} with a Dirichlet Process prior that automatically determines the number of prototypes per class.
Using this algorithm, we build a prototype bank $\mathcal{P} = \{\mathcal{P}_c\}_{c \in \mathcal{K}_t}$ that holds a prototype set $\mathcal{P}_c$ for each known class $c$.
To reflect intra-class diversity, $\mathcal{P}_c$ contains $J_c$ prototypes, where $J_c$ is determined by the data and differs across classes.
Each prototype $k$ is stored as sufficient statistics, namely the sum $\mathbf{S}_{c,k}$ of the embeddings assigned to it and their count $N_{c,k}$:
\begin{equation}
    \mathcal{P}_c = \bigl\{(\mathbf{S}_{c,k},\; N_{c,k})\bigr\}_{k=1}^{J_c}, \quad
    \mathbf{S}_{c,k} = \!\!\sum_{q \in \mathcal{Q}_{c,k}}\!\! \mathbf{e}_q, \quad N_{c,k} = |\mathcal{Q}_{c,k}|,
    \label{eq:proto_set}
\end{equation}
where $\mathcal{Q}_{c,k}$ is the set of foreground proposals of class $c$ assigned to prototype $k$, and $\boldsymbol{\mu}_{c,k} = \mathbf{S}_{c,k}/\|\mathbf{S}_{c,k}\|$ is its mean direction.
The bank is built in a single pass over the foreground proposals: each $\mathbf{e}_q$ of class $c$ is compared with the mean directions in $\mathcal{P}_c$ by cosine similarity, and if the highest similarity exceeds a threshold $\tau$, it is added to the $\mathbf{S}_{c,k}$ and $N_{c,k}$ of that prototype; otherwise, it starts a new prototype in $\mathcal{P}_c$.
Only $(\mathbf{S}_{c,k}, N_{c,k})$ are stored, not raw feature vectors, making memory consumption independent of dataset size and proportional only to the total number of discovered prototypes.
The threshold $\tau$ is the sole clustering hyperparameter: a higher $\tau$ yields tighter and more numerous prototypes.

\paragraph{Attribute Co-occurrence Graph.}
\label{sec:ppmi}

In parallel with clustering, we accumulate an attribute co-occurrence matrix $\mathbf{C} \in \mathbb{R}^{N_a \times N_a}$ over foreground proposals.
Since $E_\text{att}$ (\cref{eq:attr_embed}) is z-score normalized, a positive entry marks an attribute that stands out for that proposal; we therefore binarize it at zero, $\mathbf{b}(q) = \mathbb{1}[E_\text{att}[q,:] > 0]$, and accumulate pairwise co-occurrences over all foreground proposals as $\mathbf{C} \mathrel{+}= \mathbf{b}(q)\, \mathbf{b}(q)^\top$.
However, raw co-occurrence counts are still biased toward frequent attributes that co-occur with everything by chance.
Since the downstream objectness score (\cref{sec:unknown}) relies on propagation through this graph, such frequency bias would produce noisy scores that cannot reliably distinguish unknown objects from known ones, degrading detection precision.
To isolate genuine associations, we convert $\mathbf{C}$ into an attribute co-occurrence graph $\mathbf{A} \in \mathbb{R}^{N_a \times N_a}$ via Positive Pointwise Mutual Information (PPMI).
For attributes $a_i, a_j \in \mathcal{A}$, let $P(a_i, a_j) = \mathbf{C}_{ij} / \sum_{i',j'} \mathbf{C}_{i'j'}$ and $P(a_i) = \sum_j \mathbf{C}_{ij} / \sum_{i',j'} \mathbf{C}_{i'j'}$ denote the joint and marginal frequencies derived from $\mathbf{C}$:
\begin{equation}
    \text{PMI}(a_i, a_j) = \log \frac{P(a_i, a_j)}{P(a_i)\,P(a_j)}, \quad
    \mathbf{A}_{ij} = \max\bigl(\text{PMI}(a_i, a_j),\, 0\bigr),
    \label{eq:ppmi}
\end{equation}
where $\max(\cdot, 0)$ retains only positively associated pairs and discards negative associations that are uninformative for propagation.
Self-loops are removed and rows $\ell_1$-normalized to form a row-stochastic propagation matrix.

\subsection{Known-Class Detection}
\label{sec:known}

At inference, we score each proposal against the prototype bank with MAS, calibrate it to the scale of the detector's text logits, and fuse the two for known-class detection.

\paragraph{Mixture-Aggregate Score (MAS).}
\label{sec:proto_score}
Given the prototypes $\boldsymbol{\mu}_{c,k}$ in $\mathcal{P}_c$, a naive approach simply selects the cosine similarity to the nearest prototype, $\max_k \mathbf{e}_q^\top \boldsymbol{\mu}_{c,k}$.
However, not all prototypes are equally reliable: some represent compact, well-populated sub-clusters while others may be diffuse or rare.
We therefore derive per-prototype statistics from the sufficient statistics:
\begin{equation}
    \pi_{c,k} = \frac{N_{c,k}}{\sum_{k'} N_{c,k'}}, \quad
    \bar{R}_{c,k} = \frac{\|\mathbf{S}_{c,k}\|}{N_{c,k}}, \quad
    \kappa_{c,k} = \frac{\bar{R}_{c,k}(D - \bar{R}_{c,k}^2)}{1 - \bar{R}_{c,k}^2},
    \label{eq:cluster_stats}
\end{equation}
where $\pi_{c,k}$ is the mixing proportion (fraction of samples in prototype $k$), $\bar{R}_{c,k}$ is the mean resultant length, and $\kappa_{c,k}$ is the concentration estimated via the Banerjee approximation~\cite{vmf_banerjee}: higher $\kappa$ indicates a tighter cluster around $\boldsymbol{\mu}$, and lower $\kappa$ a diffuse cluster whose mean direction is less reliable.
Using these statistics, we aggregate across all prototypes via a weighted sum:
\begin{equation}
    z_\text{MAS}[q,c] = \sum_{k=1}^{J_c} w_{c,k}\;\mathbf{e}_q^\top \boldsymbol{\mu}_{c,k}, \quad
    w_{c,k} = \frac{\pi_{c,k}\,\log \max(\kappa_{c,k},\,1)}{\sum_{k'} \pi_{c,k'}\,\log \max(\kappa_{c,k'},\,1)},
    \label{eq:proto_score}
\end{equation}
where $w_{c,k}$ up-weights prototypes that are both prevalent (high $\pi$) and compact (high $\kappa$), yielding more reliable similarity estimates than the naive maximum.
Since MAS logits and text logits occupy different ranges, we apply z-score calibration to obtain the MAS probability:
\begin{equation}
    P_\text{MAS}(c \mid q) = \sigma\bigl(\bar{z}_\text{MAS}[q,c]\bigr), \quad
    \bar{z}_\text{MAS} = \frac{z_\text{MAS} - \mu_m}{s_m} \cdot s_t + \mu_t,
    \label{eq:calibration}
\end{equation}
where $(\mu_m, s_m)$ and $(\mu_t, s_t)$ are the mean and standard deviation of $z_\text{MAS}$ and $z_\text{cls}$ (\cref{eq:cls_logit}) over all proposals and classes in the current image.

\paragraph{Score Fusion.}
\label{sec:fusion}
The fused score linearly combines MAS with the original VLOD's text-based probability $P_\text{text}(c \mid q) = \sigma(z_\text{cls}[q, c])$:
\begin{equation}
    P_\text{fused}(c \mid q) = \beta \cdot P_\text{MAS}(c \mid q) + (1 - \beta) \cdot P_\text{text}(c \mid q),
    \label{eq:fusion}
\end{equation}
where $\beta \in [0,1]$ controls the MAS contribution.

\subsection{Unknown Object Detection}
\label{sec:unknown}

\paragraph{Attribute Objectness Score (AOS).}
\label{sec:aos}
AOS combines two complementary attribute-based signals. The \textbf{superclass score} $O_\text{sc}$ takes the strongest response among superclass attributes (\eg, ``animal'' or ``furniture''), indicating that the proposal is some kind of object. The \textbf{co-occurrence score} $O_\text{co}$ propagates the proposal's soft attribute activations $\sigma(z_\text{att}[q,:])$ through the graph $\mathbf{A}$ (\cref{eq:ppmi}), and is high when its attributes co-occur as they typically do on objects:
\begin{equation}
    O_\text{sc}(q) = \max_{a \in \mathcal{A}_\text{super}} \sigma(z_\text{att}[q, a]), \quad
    O_\text{co}(q) = \max_j \bigl(\sigma(z_\text{att}[q,:])^\top \mathbf{A}\bigr)_j.
    \label{eq:aos_components}
\end{equation}

\paragraph{Unknown Score.}
The unknown score weights AOS by the complement of the known-class confidence:
\begin{equation}
    P_u(q) = O_\text{aos}(q) \cdot \bigl(1 - \max_c P_\text{fused}(c \mid q)\bigr), \quad
    O_\text{aos}(q) = \max\bigl(O_\text{sc}(q),\, O_\text{co}(q)\bigr).
    \label{eq:unknown_score}
\end{equation}
High AOS combined with low known-class confidence indicates an unknown.
At inference, $P_u$ is appended to the $C_t$ known-class scores and each proposal takes the label with the highest of these $C_t+1$ scores; since $P_u$ vanishes whenever a known class is confident, a confidently known proposal is not also scored as unknown.

\section{Experiments}
\label{sec:experiments}

\subsection{Experimental Setting}
\label{sec:exp_setting}

\paragraph{Datasets and Metrics.}
Following previous OWOD work~\cite{ore,owdetr,owovd}, we evaluate on two benchmarks composed of MS~COCO~\cite{coco} and PASCAL~VOC~\cite{voc}:
\textbf{M-OWODB} (Superclass-Mixed) splits 80 classes into four non-overlapping tasks of 20 classes each, mixing superclass categories across tasks.
\textbf{S-OWODB} (Superclass-Separated) uses only COCO classes, also divided into four tasks, where each task contains classes from distinct superclass groups.
Detailed dataset statistics are provided in Sec.~B of the supplementary.
For known classes, we report mean Average Precision (mAP) at IoU threshold 0.50, measured separately for previously known, currently introduced, and all known categories.
For unknown classes, we adopt U-Recall (recall for unknowns) as the primary metric and U-mAP (unknown-class average precision) for precision-aware evaluation.
We also report the harmonic mean (H-Score) of known mAP and U-Recall to assess the trade-off between the two objectives.

\paragraph{Implementation Details.}
We adopt YOLO-World~\cite{yoloworld} with the CLIP-ViT-B/32~\cite{clip} text encoder as the frozen VLOD, using the Large configuration (YOLOv8-L with 512-dimensional embeddings).
All model parameters are frozen; the learning rate is set to 0.
For fusion and clustering, we set $\beta = 0.30$ and $\tau = 0.40$.
All experiments use a single RTX~4090 GPU.
The forward pass over the labeled data completes in a single epoch with zero gradient computation.
Our implementation is based on MMDetection~\cite{mmdet}.
Further implementation details are in Sec.~B of the supplementary. CAVE's task adaptation finished in \textbf{${\sim}76$\,s} on a single GPU, whereas OW-OVD required \textbf{${\sim}7.7$\,h} of prompt tuning ($\sim$368$\times$ longer); detailed cost and memory comparisons are in Sec.~D of the supplementary.


\begin{table*}[t]
\caption{Experimental results on M-OWODB (top) and S-OWODB (bottom).
Results are reported in terms of mean average precision (mAP) for known classes, unknown class recall (U-Rec), and their harmonic mean (H-Score).
The best performance is highlighted in \textbf{bold}, with the second-best performance \underline{underlined}.
$\dagger$ denotes reproduced results after correcting the M-OWODB annotation-duplication bug identified in~\cite{o1o}.
$\star$ denotes the zero-shot VLOD baseline without OWOD capability.}
\resizebox{1.\textwidth}{!}{%
\setlength{\tabcolsep}{2pt}
\renewcommand{\arraystretch}{1.6}
\begin{tabular}{l|cgy|cccgy|cccgy|ccc}
\specialrule{2pt}{0pt}{0pt}
Task IDs & \multicolumn{3}{c|}{Task 1} & \multicolumn{5}{c|}{Task 2} & \multicolumn{5}{c|}{Task 3} & \multicolumn{3}{c}{Task 4} \\
\specialrule{1pt}{0pt}{0pt}
 \large{Method} & \renewcommand{\arraystretch}{1.2}{\begin{tabular}[c]{@{}c@{}}Current\\mAP\end{tabular}} & U-Rec & H-Score & \renewcommand{\arraystretch}{1.2}{\begin{tabular}[c]{@{}c@{}}Previous\\mAP\end{tabular}} & \renewcommand{\arraystretch}{1.2}{\begin{tabular}[c]{@{}c@{}}Current\\mAP\end{tabular}} & \renewcommand{\arraystretch}{1.2}{\begin{tabular}[c]{@{}c@{}}Known\\mAP\end{tabular}} & U-Rec & H-Score & \renewcommand{\arraystretch}{1.2}{\begin{tabular}[c]{@{}c@{}}Previous\\mAP\end{tabular}} & \renewcommand{\arraystretch}{1.2}{\begin{tabular}[c]{@{}c@{}}Current\\mAP\end{tabular}} & \renewcommand{\arraystretch}{1.2}{\begin{tabular}[c]{@{}c@{}}Known\\mAP\end{tabular}}& U-Rec & H-Score & \renewcommand{\arraystretch}{1.2}{\begin{tabular}[c]{@{}c@{}}Previous\\mAP\end{tabular}} & \renewcommand{\arraystretch}{1.2}{\begin{tabular}[c]{@{}c@{}}Current\\mAP\end{tabular}} & \renewcommand{\arraystretch}{1.2}{\begin{tabular}[c]{@{}c@{}}Known\\mAP\end{tabular}}\\
\hline
YOLO-World$^{\star}$~\cite{yoloworld} & 74.7 & -- & -- & 75.0 & 55.2 & 65.1 & -- & -- & 65.1 & 52.1 & 60.8 & -- & -- & 61.0 & 43.2 & 56.5 \\
\hline
ORE~\cite{ore}                         & 56.0 & 4.9  & 9.0  & 52.7 & 26.0 & 39.4 & 2.9  & 5.4  & 38.2 & 12.7 & 29.7 & 3.9  & 6.9  & 29.6 & 12.4 & 25.3 \\
OW-DETR~\cite{owdetr}                  & 59.2 & 7.5  & 13.3 & 53.6 & 33.5 & 42.9 & 6.2  & 10.8 & 38.3 & 15.8 & 30.8 & 5.7  & 9.6  & 31.4 & 17.1 & 27.8 \\
CAT~\cite{cat}                         & 60.0 & 23.7 & 34.0 & 55.5 & 32.7 & 44.1 & 19.1 & 26.7 & 42.8 & 18.7 & 34.8 & 24.4 & 28.7 & 34.4 & 16.6 & 29.9 \\
PROB$^{\dagger}$~\cite{prob}           & 66.4 & 28.3 & 39.7 & 62.6 & 39.2 & 50.9 & 26.4 & 34.8 & 49.6 & 33.5 & 44.2 & 29.3 & 35.2 & 44.0 & 26.5 & 39.7 \\
OrthogonalDet$^{\dagger}$~\cite{orth}  & 65.1 & 36.3 & 46.6 & 58.2 & 44.2 & 51.2 & 30.2 & 38.0 & 50.9 & \underline{40.1} & \underline{47.3} & 28.7 & 35.7 & \underline{49.1} & \underline{31.5} & \underline{44.7} \\
O1O~\cite{o1o}                         & 65.1 & 49.3 & 56.1 & 61.0 & \underline{45.0} & 53.0 & 50.3 & 51.6 & 50.0 & 36.5 & 45.5 & 49.5 & 47.4 & 46.2 & 31.0 & 42.4 \\
OWOBJ~\cite{owobj}                     & 61.4 & 23.6 & 34.1 & 58.4 & 34.4 & 45.7 & 23.8 & 31.3 & 44.8 & 27.8 & 38.8 & 25.1 & 30.5 & 36.4 & 20.7 & 32.0 \\
\hline
OW-OVD~\cite{owovd}  & \underline{69.4} & \underline{50.0} & \underline{58.1} & \underline{69.5} & 41.7 & \underline{55.6} & \underline{51.7} & \underline{53.6} & \underline{55.5} & 29.8 & 46.9 & \underline{50.6} & \underline{48.7} & 47.0 & 25.2 & 41.6 \\
\hline
\textbf{CAVE (Ours)}  & \textbf{75.1} & \textbf{75.7} & \textbf{75.4} & \textbf{75.3} & \textbf{56.2} & \textbf{65.8} & \textbf{79.6} & \textbf{72.0} & \textbf{65.9} & \textbf{52.0} & \textbf{61.3} & \textbf{81.0} & \textbf{69.8} & \textbf{61.3} & \textbf{47.3} & \textbf{57.8} \\
\hline \hline
YOLO-World$^{\star}$~\cite{yoloworld} & 78.6 & -- & -- & 78.7 & 64.1 & 71.0 & -- & -- & 71.1 & 60.7 & 67.6 & -- & -- & 67.7 & 61.2 & 66.1 \\
\hline
ORE~\cite{ore}                         & 61.4 & 1.5  & 2.9  & 56.5 & 26.1 & 40.6 & 3.9  & 7.1  & 38.7 & 23.7 & 33.7 & 3.6  & 6.5  & 33.6 & 26.3 & 31.8 \\
OW-DETR~\cite{owdetr}                  & 71.5 & 5.7  & 10.6 & 62.8 & 27.5 & 43.8 & 6.2  & 10.9 & 45.2 & 24.9 & 38.5 & 6.9  & 11.7 & 38.2 & 28.1 & 33.1 \\
CAT~\cite{cat}                         & 74.2 & 24.0 & 36.3 & 67.6 & 35.5 & 50.7 & 23.0 & 31.6 & 51.2 & 32.6 & 45.0 & 24.6 & 31.8 & 45.4 & 35.1 & 42.8 \\
PROB~\cite{prob}                       & 73.4 & 17.6 & 28.4 & 66.3 & 36.0 & 50.4 & 22.3 & 30.9 & 47.8 & 30.4 & 42.0 & 24.8 & 31.2 & 42.6 & 31.7 & 39.9 \\
OrthogonalDet~\cite{orth}              & 71.6 & 24.6 & 36.6 & 64.0 & 39.9 & 51.3 & 27.9 & 36.1 & 52.1 & 42.2 & 48.8 & 31.9 & 38.6 & 48.7 & 38.8 & 46.2 \\
O1O~\cite{o1o}                         & 72.6 & 49.8 & 59.1 & 65.3 & 44.9 & 54.6 & 51.1 & 52.8 & 49.5 & 41.5 & 46.8 & 48.1 & 47.4 & 47.3 & 42.0 & 45.9 \\
OWOBJ~\cite{owobj}                     & 76.2 & 22.3 & 34.5 & 69.8 & 41.0 & 54.8 & 28.7 & 37.7 & 50.6 & 35.7 & 46.8 & 30.9 & 37.2 & 46.7 & 36.9 & 43.2 \\
\hline
OW-OVD~\cite{owovd}  & \underline{78.6} & \underline{76.2} & \underline{77.4} & \underline{78.5} & \underline{61.5} & \underline{69.6} & \underline{79.8} & \underline{74.4} & \underline{69.6} & \underline{55.1} & \underline{64.7} & \underline{78.4} & \underline{70.9} & \underline{64.8} & \underline{56.3} & \underline{62.7} \\
\hline
\textbf{CAVE (Ours)}  & \textbf{79.0} & \textbf{76.9} & \textbf{77.9} & \textbf{78.7} & \textbf{64.3} & \textbf{71.1} & \textbf{81.5} & \textbf{75.9} & \textbf{70.2} & \textbf{60.4} & \textbf{66.9} & \textbf{80.5} & \textbf{73.1} & \textbf{65.9} & \textbf{61.1} & \textbf{64.7} \\
\specialrule{2pt}{0pt}{0pt}
\end{tabular}%
}
\label{tab:main}
\end{table*}
\subsection{Comparison with State-of-the-Art}
\label{sec:exp_comparison}

\Cref{tab:main} presents results on M-OWODB (top) and S-OWODB (bottom).
In the main results, CAVE achieves the highest known-class mAP and U-Recall at every task, surpassing both the zero-shot VLOD and OW-OVD.
Especially on M-OWODB, the advantage over OW-OVD grows as tasks accumulate: the known-mAP gap widens from \textbf{+5.7} at Task~1 to \textbf{+16.2} at Task~4, because prompt tuning degrades the VLOD's original zero-shot capability across incremental stages while our training-free approach preserves it.
The unknown-detection gap is similarly pronounced, with CAVE leading in U-Recall by an average of \textbf{+28.0} over OW-OVD across Tasks~1--3 and achieving the highest H-Score at every task, confirming a favorable balance between known and unknown performance.
On S-OWODB, where the superclass-separated split makes prompt tuning less harmful, CAVE still consistently outperforms OW-OVD and all other training-based methods---\textbf{+2.0} known mAP at Task~4 (64.7 \vs 62.7) and \textbf{+1.5} average U-Recall on Tasks~1--3. Additional experiments across YOLO-World scales, CLIP variants, and Grounding DINO confirm that these gains are not tied to a specific backbone or VLOD family (Sec.~C of the supplementary).

\subsection{Ablation and Analysis}
\label{sec:ablation}

\paragraph{Known Detection Analysis.}
\Cref{tab:ablation} ablates the embedding composition: each modality alone improves the final Task~4 mAP over the zero-shot baseline, attribute-only outperforms visual-only, and their concatenation $E_\text{uni}=[E_\text{vis};E_\text{att}]$ achieves the best Task~4 mAP (57.8), validating the unified representation.
\Cref{tab:beta,tab:tau} sweep the fusion weight $\beta$ and the clustering threshold $\tau$. $\beta=0.30$ maximizes Task~4 (final-task) mAP, and held-out validation on the adaptation data selects nearly the same value (Sec.~\ref{sec:suppl_beta_heldout}). The result also remains stable across $\tau\in[0.3,0.6]$, indicating robustness to the clustering granularity. Notably, $\beta=1.0$ (MAS only, no text signal) still reaches 37.8 mAP at Task~4, showing that prototype-based scoring captures discriminative class structure on its own---useful when class names are unavailable or unreliable. This is enabled by the visual-attribute prototypes, which encode multi-modal appearance cues beyond what a single text embedding per class can capture.
\Cref{tab:scoring_mode} compares MAS against naive max (nearest-prototype cosine): MAS's gain widens with task index (+0.9 at T4), confirming that cluster-informed weighting via $\pi_{c,k}$ and $\kappa_{c,k}$ scales better as intra-class diversity grows and a single nearest-prototype score becomes increasingly inadequate.

\begin{table*}[!t]
\caption{Ablation of embedding composition on M-OWODB. Attribute / Visual indicate which embeddings ($E_\text{att}$ / $E_\text{vis}$) compose the unified embedding $E_\text{uni}$ for CAVE. No checkmarks correspond to the zero-shot baseline (text-only). Best per column in \textbf{bold}, second-best \underline{underlined}.}
\resizebox{\textwidth}{!}{%
\setlength{\tabcolsep}{6pt}
\renewcommand{\arraystretch}{1.4}
\begin{tabular}{cc|c|ccc|ccc|ccy}
\specialrule{2pt}{0pt}{0pt}
\multicolumn{2}{c|}{} & Task 1 & \multicolumn{3}{c|}{Task 2} & \multicolumn{3}{c|}{Task 3} & \multicolumn{3}{c}{Task 4} \\
\specialrule{1pt}{0pt}{0pt}
Attribute & Visual &
\renewcommand{\arraystretch}{1.2}{\begin{tabular}[c]{@{}c@{}}Current\\mAP\end{tabular}} &
\renewcommand{\arraystretch}{1.2}{\begin{tabular}[c]{@{}c@{}}Previous\\mAP\end{tabular}} &
\renewcommand{\arraystretch}{1.2}{\begin{tabular}[c]{@{}c@{}}Current\\mAP\end{tabular}} &
\renewcommand{\arraystretch}{1.2}{\begin{tabular}[c]{@{}c@{}}Known\\mAP\end{tabular}} &
\renewcommand{\arraystretch}{1.2}{\begin{tabular}[c]{@{}c@{}}Previous\\mAP\end{tabular}} &
\renewcommand{\arraystretch}{1.2}{\begin{tabular}[c]{@{}c@{}}Current\\mAP\end{tabular}} &
\renewcommand{\arraystretch}{1.2}{\begin{tabular}[c]{@{}c@{}}Known\\mAP\end{tabular}} &
\renewcommand{\arraystretch}{1.2}{\begin{tabular}[c]{@{}c@{}}Previous\\mAP\end{tabular}} &
\renewcommand{\arraystretch}{1.2}{\begin{tabular}[c]{@{}c@{}}Current\\mAP\end{tabular}} &
\renewcommand{\arraystretch}{1.2}{\begin{tabular}[c]{@{}c@{}}Known\\mAP\end{tabular}}\\
\specialrule{1pt}{0pt}{0pt}
\multicolumn{2}{c|}{OW-OVD~\cite{owovd}} & 69.4 & 69.5 & 41.7 & 55.6 & 55.5 & 29.8 & 46.9 & 47.0 & 25.2 & 41.6 \\
\hline
           &            & 74.7 & 75.0 & 55.2 & 65.1 & 65.1 & 52.1 & 60.8 & 61.0 & 43.2 & 56.5 \\
\checkmark &            & \textbf{75.1} & \textbf{75.3} & \underline{56.1} & \underline{65.7} & \underline{65.8} & \underline{51.7} & \underline{61.1} & \underline{61.2} & \underline{46.7} & \underline{57.6} \\
           & \checkmark & \underline{74.9} & \underline{74.9} & 55.8 & 65.3 & 65.2 & \underline{51.7} & 60.7 & 60.8 & 44.8 & 56.8 \\
\checkmark & \checkmark & \textbf{75.1} & \textbf{75.3} & \textbf{56.2} & \textbf{65.8} & \textbf{65.9} & \textbf{52.0} & \textbf{61.3} & \textbf{61.3} & \textbf{47.3} & \textbf{57.8} \\
\specialrule{2pt}{0pt}{0pt}
\end{tabular}%
}
\label{tab:ablation}
\end{table*}

\begin{table}[t]
\begin{minipage}[t]{0.48\linewidth}
\centering
\caption{Impact of $\beta$ on M-OWODB. $\beta=0$ reduces to text-only scoring. Selected $\beta$ in \textbf{bold} header.}
\resizebox{\linewidth}{!}{%
\setlength{\tabcolsep}{3pt}
\renewcommand{\arraystretch}{1.4}
\begin{tabular}{c|c|c|c|y}
\specialrule{2pt}{0pt}{0pt}
$\beta$ & T1 mAP & T2 mAP & T3 mAP & T4 mAP \\
\specialrule{1pt}{0pt}{0pt}
0    & 74.7 & 65.1 & 60.8 & 56.5 \\
0.10 & \underline{75.2} & 65.5 & \underline{61.2} & 57.3 \\
0.15 & \textbf{75.3} & \underline{65.8} & \textbf{61.3} & 57.5 \\
0.20 & \textbf{75.3} & \underline{65.8} & \underline{61.2} & \underline{57.6} \\
0.25 & \underline{75.2} & \textbf{65.9} & \underline{61.2} & \underline{57.6} \\
\textbf{0.30} & 75.1 & \underline{65.8} & \textbf{61.3} & \textbf{57.8} \\
0.35 & 75.0 & 65.7 & 60.9 & 57.5 \\
0.40 & 74.8 & 65.6 & 60.6 & 57.4 \\
\hline
1.00 & 57.0 & 50.0 & 39.8 & 37.8 \\
\specialrule{2pt}{0pt}{0pt}
\end{tabular}%
}
\label{tab:beta}
\end{minipage}\hfill
\begin{minipage}[t]{0.48\linewidth}
\centering
\caption{Impact of $\tau$ on M-OWODB. All use $\beta=0.30$. Selected $\tau$ in \textbf{bold} header.}
\resizebox{\linewidth}{!}{%
\setlength{\tabcolsep}{3pt}
\renewcommand{\arraystretch}{1.4}
\begin{tabular}{c|c|c|c|y}
\specialrule{2pt}{0pt}{0pt}
$\tau$ & T1 mAP & T2 mAP & T3 mAP & T4 mAP \\
\specialrule{1pt}{0pt}{0pt}
0.3 & \underline{75.0} & \underline{65.7} & \underline{61.1} & \underline{57.5} \\
\textbf{0.4} & \textbf{75.1} & \textbf{65.8} & \textbf{61.3} & \textbf{57.8} \\
0.5 & \underline{75.0} & \underline{65.7} & 61.0 & \underline{57.5} \\
0.6 & 74.9 & 65.5 & 60.9 & 57.3 \\
\specialrule{2pt}{0pt}{0pt}
\end{tabular}%
}
\label{tab:tau}


\caption{MAS (\cref{eq:proto_score}) vs.\ Naive max (nearest-prototype cosine) on M-OWODB.}
\resizebox{\linewidth}{!}{%
\setlength{\tabcolsep}{3pt}
\renewcommand{\arraystretch}{1.4}
\begin{tabular}{l|cccy}
\specialrule{2pt}{0pt}{0pt}
Mode & T1 mAP & T2 mAP & T3 mAP & T4 mAP \\
\specialrule{1pt}{0pt}{0pt}
Naive max     & 75.0 & 65.6 & 60.8 & 56.9 \\
\textbf{MAS}  & \textbf{75.1} & \textbf{65.8} & \textbf{61.3} & \textbf{57.8} \\
\specialrule{2pt}{0pt}{0pt}
\end{tabular}%
}
\label{tab:scoring_mode}
\end{minipage}
\end{table}

\begin{table}[t]
\begin{minipage}[t]{0.40\linewidth}
\centering
\caption{Unknown detection precision (U-mAP) on M-OWODB across Tasks 1--3.}
\resizebox{\linewidth}{!}{%
\setlength{\tabcolsep}{3pt}
\renewcommand{\arraystretch}{1.4}
\begin{tabular}{l|ccc}
\specialrule{2pt}{0pt}{0pt}
Method & Task 1 & Task 2 & Task 3 \\
\specialrule{1pt}{0pt}{0pt}
SGROD~\cite{sgrod}     & 2.4 & 4.9 & 0.3 \\
SKDF~\cite{skdf}       & 1.5 & 1.2 & 0.7 \\
KTCN~\cite{ktcn}       & 1.2 & 0.7 & 0.5 \\
\hline
OW-OVD~\cite{owovd}    & 8.6 & 4.3 & 4.0 \\
\hline
\textbf{CAVE (Ours)}   & \textbf{18.2} & \textbf{14.9} & \textbf{9.4} \\
\specialrule{2pt}{0pt}{0pt}
\end{tabular}%
}
\label{tab:u_map}
\end{minipage}\hfill
\begin{minipage}[t]{0.58\linewidth}
\centering
\caption{Ablation of unknown detection components on M-OWODB. $O_\text{sc}$: superclass score, $O_\text{co}$: co-occurrence, PPMI: frequency normalization.}
\resizebox{\linewidth}{!}{%
\setlength{\tabcolsep}{3pt}
\renewcommand{\arraystretch}{1.4}
\begin{tabular}{ccc|cc|cc|cc}
\specialrule{2pt}{0pt}{0pt}
\multicolumn{3}{c|}{Components} & \multicolumn{2}{c|}{Task 1} & \multicolumn{2}{c|}{Task 2} & \multicolumn{2}{c}{Task 3} \\
$O_\text{sc}$ & $O_\text{co}$ & PPMI & U-Rec & U-mAP & U-Rec & U-mAP & U-Rec & U-mAP \\
\specialrule{1pt}{0pt}{0pt}
\checkmark &            &            & 59.3 & \underline{15.0} & 64.5 & \underline{12.5} & 66.3 & 5.0 \\
           & \checkmark &            & 60.4 & 7.3  & 70.5 & 8.7  & 77.8 & 8.3 \\
           & \checkmark & \checkmark & 60.3 & 11.9 & 70.5 & 11.5 & 77.1 & \underline{9.0} \\
\checkmark & \checkmark &            & \textbf{75.8} & 10.6 & \underline{79.4} & 10.7 & \textbf{81.2} & 4.3 \\
\hline
\checkmark & \checkmark & \checkmark & \underline{75.7} & \textbf{18.2} & \textbf{79.6} & \textbf{14.9} & \underline{81.0} & \textbf{9.4} \\
\specialrule{2pt}{0pt}{0pt}
\end{tabular}%
}
\label{tab:unk_ablation}
\end{minipage}
\end{table}

\begin{table}[t]
\centering
\caption{Results on the new benchmarks V3-OWODB and RS-OWODB. Zero-shot and Baseline denote the base detector with text prompts only.}
\resizebox{\linewidth}{!}{%
\setlength{\tabcolsep}{2pt}
\renewcommand{\arraystretch}{1.4}
\begin{tabular}{l|l|cgy|cgy|cgy|cgy}
\specialrule{2pt}{0pt}{0pt}
\multirow{2}{*}{Benchmark} & \multirow{2}{*}{Method} & \multicolumn{3}{c|}{Task 1} & \multicolumn{3}{c|}{Task 2} & \multicolumn{3}{c|}{Task 3} & \multicolumn{3}{c}{Task 4} \\
 & & Known & U-Rec & H-Score & Known & U-Rec & H-Score & Known & U-Rec & H-Score & Known & U-Rec & H-Score \\
\specialrule{1pt}{0pt}{0pt}
\multirow{2}{*}{V3-OWODB} & Zero-shot & 16.5 & -- & -- & 14.7 & -- & -- & 11.9 & -- & -- & 10.0 & -- & -- \\
 & \textbf{CAVE (Ours)} & \textbf{19.9} & \textbf{68.8} & \textbf{30.9} & \textbf{17.5} & \textbf{73.2} & \textbf{28.2} & \textbf{14.5} & \textbf{76.4} & \textbf{24.4} & \textbf{13.2} & \textbf{78.1} & \textbf{22.6} \\
\hline
\multirow{2}{*}{RS-OWODB} & Baseline & 54.5 & -- & -- & 60.7 & -- & -- & 61.0 & -- & -- & 59.7 & -- & -- \\
 & \textbf{CAVE (Ours)} & \textbf{55.3} & \textbf{87.6} & \textbf{67.8} & 60.6 & \textbf{87.0} & \textbf{71.4} & \textbf{62.0} & \textbf{84.5} & \textbf{71.5} & \textbf{62.3} & -- & -- \\
\specialrule{2pt}{0pt}{0pt}
\end{tabular}}
\label{tab:new_bench}
\end{table}

\begin{table}[t]
\centering
\caption{Comparison with simple alternatives on M-OWODB Task~4 (known mAP and memory of the stored adaptation state).}
\resizebox{\linewidth}{!}{%
\setlength{\tabcolsep}{3pt}
\renewcommand{\arraystretch}{1.2}
\begin{tabular}{l|c|ccccccc|c|y}
\specialrule{1.5pt}{0pt}{0pt}
 & Zero-shot & Centroid & K-means & DBSCAN & HDBSCAN & FINCH & Linear probe & kNN & DP-vMF & \textbf{CAVE} \\
\specialrule{1pt}{0pt}{0pt}
T4 Known mAP & 56.5 & 56.9 & 56.9 & 56.6 & 56.8 & 56.9 & 56.5 & 57.4 & 56.9 & \textbf{57.8} \\
Memory & -- & 0.3\,MB & 241\,MB & 1{,}483\,MB & 267\,MB & 4{,}447\,MB & -- & 23\,MB & 2.0\,MB & 2.0\,MB \\
\specialrule{1.5pt}{0pt}{0pt}
\end{tabular}}
\label{tab:controls}
\end{table}

\paragraph{Unknown Detection Analysis.}
\Cref{tab:u_map} reports U-mAP, a precision-aware metric for unknown detection: CAVE substantially outperforms all baselines at every task (\eg, $18.2$ \vs $8.6$ for OW-OVD at Task~1), confirming that AOS detects unknowns with markedly higher precision.
For all methods, U-mAP decreases as tasks progress and fewer unknowns remain annotated, whereas many unannotated unknowns are still detected in practice and counted as false positives. Even so, CAVE keeps more than twice the U-mAP of OW-OVD at every task (Sec.~\ref{sec:suppl_umap_gt}).
\Cref{tab:unk_ablation} ablates the three AOS components ($O_\text{sc}$, $O_\text{co}$, PPMI): combining $O_\text{sc}$ and $O_\text{co}$ yields markedly higher U-Recall than applying either alone, while adding PPMI trades marginal recall for substantial precision gains, achieving the best U-mAP at every task (18.2/14.9/9.4). The three components play complementary roles: $O_\text{sc}$ provides recall via coarse categorical cues, $O_\text{co}$ captures attribute-pattern deviations and contributes complementary recall, and PPMI normalizes co-occurrence frequencies to suppress false positives from frequency bias.

\begin{figure}[!t]
\centering
\begin{subfigure}[t]{0.48\linewidth}
    \includegraphics[width=\linewidth]{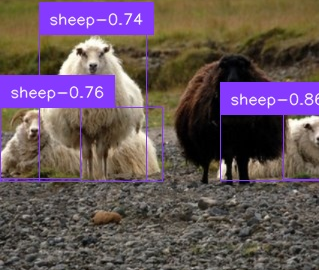}
    \caption{Text-only (baseline)}
\end{subfigure}\hfill
\begin{subfigure}[t]{0.48\linewidth}
    \includegraphics[width=\linewidth]{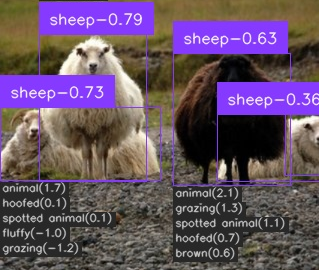}
    \caption{\textbf{CAVE (Ours)}}
\end{subfigure}
\caption{Qualitative comparison. (a)~The baseline misses the black sheep. (b)~CAVE detects all instances. Displayed attributes are the top-responding attribute logits for each instance.}
\label{fig:qual}
\end{figure}

\begin{figure}[!t]
\centering
\begin{subfigure}[t]{0.48\linewidth}
    \includegraphics[width=\linewidth]{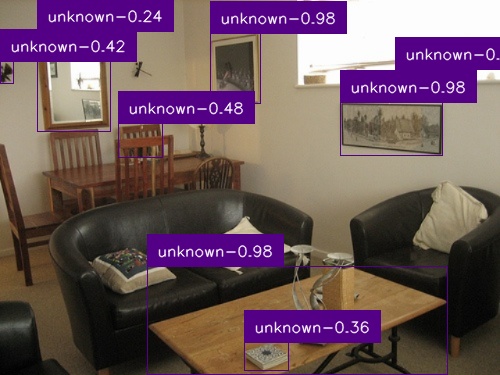}
    \caption{$O_\text{sc}$ (superclass score) only}
\end{subfigure}\hfill
\begin{subfigure}[t]{0.48\linewidth}
    \includegraphics[width=\linewidth]{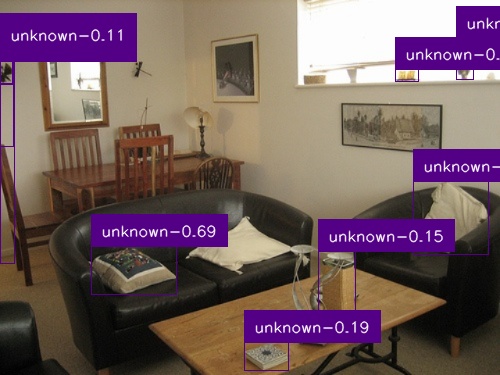}
    \caption{$O_\text{co}$ (co-occurrence score) only}
\end{subfigure}
\caption{AOS component comparison at Task~1. Known classes (\emph{dining table}, \emph{sofa}, \emph{chair}) are omitted for clarity. (a)~$O_\text{sc}$ responds to objects with clear categorical identity. (b)~$O_\text{co}$ responds to objects with distinctive visual attribute patterns. The two signals are complementary.}
\label{fig:aos_qual}
\end{figure}

\paragraph{Generalization to New Benchmarks.}
To test generalization beyond COCO categories, we build V3-OWODB from the large-vocabulary V3Det~\cite{v3det} and RS-OWODB from the remote-sensing DIOR~\cite{dior} (Sec.~\ref{sec:suppl_new_bench}).
As shown in \cref{tab:new_bench}, CAVE improves known-class mAP on both benchmarks while reaching high unknown recall, without any change to its hyperparameters.

\paragraph{Comparison with Simple Alternatives.}
We further replace DP-vMF-means and MAS with simpler alternatives on the same embedding (\cref{tab:controls}): clustering methods such as K-means, DBSCAN~\cite{dbscan}, HDBSCAN~\cite{hdbscan}, and FINCH~\cite{finch}, as well as a linear probe and kNN, all fall below CAVE, which reaches the best Task~4 mAP with only 2.0\,MB of stored statistics.
Notably, DP-vMF-means alone does not exceed the other clustering methods, and the gain comes from combining it with MAS.

\paragraph{Qualitative Analysis.}
\Cref{fig:qual} shows that CAVE detects a visually atypical black sheep that the text-only baseline misses, by assigning distinct visual-attribute prototypes (white sheep $\to$ \emph{white}, \emph{fuzzy}; black sheep $\to$ \emph{brown}, \emph{grazing}). \Cref{fig:aos_qual} contrasts the two AOS components: $O_\text{sc}$ activates on objects with clear categorical identity (\eg, mirror, lamp), while $O_\text{co}$ highlights objects with distinctive attribute patterns (\eg, patterned cushion, glass ornament), confirming complementary unknown coverage. Additional visualizations are in Sec.~E of the supplementary.

\section{Conclusion}
\label{sec:conclusion}

In this paper, we propose CAVE, a fully training-free framework for Open World Object Detection.
Adapting a pre-trained VLOD to OWOD typically requires gradient-based fine-tuning, which not only limits deployment on resource-constrained devices but also degrades the detector's own zero-shot capability.
CAVE addresses both issues by extracting visual and attribute statistics from a single forward pass and leveraging them at inference through MAS for known-class detection and AOS for unknown discovery, all without any parameter updates.
This adaptation completes in about 76\,s, roughly 368$\times$ faster than prompt tuning.
Experiments on M-OWODB and S-OWODB show that CAVE surpasses training-based OWOD methods across all incremental tasks, and further results on a large-vocabulary and a remote-sensing benchmark show that it generalizes beyond them. These results open a practical path toward real-world OWOD where a detector adapts to new environments without any gradient updates.

\paragraph{Limitations.}
CAVE relies on an attribute vocabulary $\mathcal{A}$ and a superclass subset $\mathcal{A}_\text{super}$ derived from VAW and GoldG, which target generic everyday concepts.
On domains where these attributes provide weak coverage, CAVE may require domain-specific vocabulary curation.

\clearpage
\begin{ack}
This work was supported by the National Research Foundation of Korea (NRF) grant funded by the Korea government (MSIT) (RS-2026-25480253), the ``Advanced GPU Utilization Support Program'' funded by the Government of the Republic of Korea (Ministry of Science and ICT), and the Institute of Information \& Communications Technology Planning \& Evaluation (IITP) grant funded by the Korea government (MSIT) (IITP-2026-RS-2026-25615490, AI Star Fellowship Support Program, RS-2019-II190079, Artificial Intelligence Graduate School Program (Korea University), and RS-2024-00457882, AI Research Hub Project).
\end{ack}

\bibliographystyle{plainnat}
\bibliography{main}

\clearpage
\appendix
\nocite{ore}
\raggedbottom
\renewcommand{\bottomfraction}{0.8}
\renewcommand{\textfraction}{0.1}
\setcounter{page}{1}
\setcounter{table}{0}
\setcounter{figure}{0}
\setcounter{equation}{0}

\captionsetup[table]{name=S.Table}
\captionsetup[figure]{name=S.Figure}

\begin{center}
\textbf{\Large Training-Free Open World Object Detection}\\[0.3em]
\textbf{\Large Supplementary Material}
\end{center}

\noindent
{\large\textbf{Supplementary Outline}}\\[0.4em]

\TOCMain{sec:suppl_attr}{Attribute Vocabulary Composition}
\TOCNew
\TOCMain{sec:suppl_settings}{Experiment Settings}
\TOCSub{sec:suppl_benchmark}{Benchmark Configuration}
\TOCSub{sec:suppl_impl}{Implementation Details}
\TOCNew
\TOCMain{sec:suppl_analysis}{Extended Analysis}
\TOCSub{sec:suppl_model}{Cross-Model Generalization}
\TOCSub{sec:suppl_gdino}{Cross-VLOD Generalization}
\TOCSub{sec:suppl_embed_composition}{Extended Embedding Composition Analysis}
\TOCNew
\TOCMain{sec:suppl_cost}{Computational Cost Analysis}
\TOCSub{sec:suppl_cost_adapt}{Training vs.\ Training-Free Cost}
\TOCSub{sec:suppl_cost_infer}{Deployment Overhead}
\TOCNew
\TOCMain{sec:suppl_qualitative}{Qualitative Results}
\TOCSub{sec:suppl_qual_task}{Incremental Open-World Detection}
\TOCSub{sec:suppl_qual_attr}{Attribute Activation Examples}
\TOCSub{sec:suppl_qual_unknown}{Unknown Detection Examples}
\TOCNew
\TOCMain{sec:suppl_more}{Additional Analyses}
\TOCSub{sec:suppl_beta_heldout}{Held-out Selection of $\beta$}
\TOCSub{sec:suppl_controls}{Comparison with Simple Alternatives}
\TOCSub{sec:suppl_umap_gt}{Unknown Ground Truth and U-mAP}
\TOCSub{sec:suppl_perclass}{Per-Class Contribution of the Two Embeddings}
\TOCSub{sec:suppl_predbox}{Adaptation on Predicted Boxes}
\TOCSub{sec:suppl_scoring_notes}{Further Notes on Scoring}
\TOCNew
\TOCMain{sec:suppl_new_bench}{Additional Benchmarks}
\TOCSub{sec:suppl_v3}{V3-OWODB}
\TOCSub{sec:suppl_rs}{RS-OWODB}

\hrule

\appendix
In this supplementary material, we provide additional details and analyses that complement the main paper.
\cref{sec:suppl_attr} describes the attribute vocabulary construction.
\cref{sec:suppl_settings} covers benchmark settings and implementation details.
\cref{sec:suppl_analysis} presents extended analysis on cross-model and cross-VLOD generalization, and embedding composition.
\cref{sec:suppl_cost} provides computational cost analysis.
\cref{sec:suppl_qualitative} presents qualitative detection results.
\cref{sec:suppl_more} provides additional analyses, and \cref{sec:suppl_new_bench} reports results on two additional benchmarks, V3-OWODB and RS-OWODB.

\clearpage

\section{Attribute Vocabulary Composition}
\label{sec:suppl_attr}

Our attribute vocabulary $\mathcal{A}$ ($N_a = 512$) is composed of \emph{three complementary sources}: a curated visual-attribute taxonomy (VAW), a paper-defined superclass list, and a caption-derived discovery corpus (GoldG). This composition is deliberate---relying on VAW alone would inherit its annotator-driven bias, whereas augmenting with caption-mined descriptors aligns the vocabulary with the distribution of natural-language object descriptions seen during VLM pre-training, and superclass terms provide a coarse-grained signal for unknown-object detection.

\noindent\textbf{(1) VAW seed (325 attributes).}
We initialize a seed vocabulary $\mathcal{V}_\text{vaw}$ from the Visual Attributes in the Wild (VAW)~\cite{vaw} dataset, which provides attribute annotations across diverse types (color, material, shape, texture, pattern, state, \etc). Two filters are applied:
\emph{(i) Class-name leakage:} attributes matching a known class name (\eg, ``riding bike'' for \emph{bicycle}) are discarded to prevent vocabulary leakage.
\emph{(ii) Bias-sensitive descriptors:} we exclude terms related to hair color, skin color, and race (\eg, ``blond'', ``dark skinned'', ``asian''), as well as person-specific activity phrases (\eg, ``playing baseball'', ``wearing glasses'') that describe human actions rather than visual object properties.
After deduplication, $|\mathcal{V}_\text{vaw}| = 325$.

\noindent\textbf{(2) Superclass (23 attributes).}
We add $|\mathcal{V}_\text{super}| = 23$ paper-defined superclass terms for the objectness signal (Sec.~3.5 of the main paper):
\textit{animal, plant, food, fruit, clothing, furniture, vehicle, tool, weapon, electronic device, machine, container, instrument, sports equipment, artwork, document, natural object, accessory, toy, street fixture, component, kitchenware, and appliance}.

\noindent\textbf{(3) GoldG augmentation (164 attributes).}
We augment $\mathcal{V}_\text{vaw}\cup\mathcal{V}_\text{super}$ with new descriptive words mined from GoldG captions~\cite{glip}, the grounded image--text corpus used to pre-train YOLO-World. In a single pass over the captions, we accumulate a frequency map $\mathcal{F}$ over lemmas that (a) do not already appear in $\mathcal{V}_\text{vaw}\cup\mathcal{V}_\text{super}$, and (b) play a syntactically descriptive role---adjective (``shiny''), participial modifier (``broken'' in ``broken window''), compound modifier (``leather'' in ``leather bag''), or noun in a material phrase (``stone'' in ``made of stone'')---as determined by the spaCy dependency parser. The same class-leakage and bias filters are applied to $\mathcal{F}$.
We then rank the surviving lemmas by descending frequency and take the top-$K$, with $K$ chosen so that the final vocabulary
\[
\mathcal{A} = \mathcal{V}_\text{vaw} \,\cup\, \mathcal{V}_\text{super} \,\cup\, \mathcal{V}_\text{gold}
\]
reaches the target $N_a = 512$, giving $|\mathcal{V}_\text{gold}| = 164$.

S.Table~\ref{tab:suppl_attr_comp} summarizes the composition by source.
Notably, caption-mined descriptors contribute $\sim$32\% of the final vocabulary, so the attribute space is not dominated by VAW's annotator-curated set.

\begin{table}[!htbp]
\caption{Composition of the attribute vocabulary $\mathcal{A}$ ($N_a=512$) by source. The vocabulary is treated as a flat list at runtime; cross-source duplicates are removed (earlier sources keep precedence).}
\centering
\footnotesize
\setlength{\tabcolsep}{3pt}
\renewcommand{\arraystretch}{1.1}
\begin{tabular}{l|r|r|l}
\specialrule{1.5pt}{0pt}{0pt}
Source & \# & \% & Representative examples \\
\specialrule{1pt}{0pt}{0pt}
Superclass (paper-defined)        & 23  & 4.5  & animal, vehicle, kitchenware, appliance \\
VAW seed~\cite{vaw}               & 325 & 63.5 & black, wooden, striped, round, broken, sliced \\
GoldG caption-mined~\cite{glip}   & 164 & 32.0 & parked, holding, decorated, vintage, exposed \\
\hline
\textbf{Total (unique)}           & \textbf{512} & \textbf{100.0} & \\
\specialrule{1.5pt}{0pt}{0pt}
\end{tabular}
\label{tab:suppl_attr_comp}
\end{table}

\FloatBarrier
\section{Experiment Settings}
\label{sec:suppl_settings}

\subsection{Benchmark Configuration}
\label{sec:suppl_benchmark}

S.Table~\ref{tab:suppl_dataset} summarizes the benchmark configurations.
\textbf{M-OWODB} (Superclass-Mixed) places all 20 Pascal VOC classes into Task~1 and distributes the remaining 60 MS-COCO classes across Tasks~2--4.
Because super-categories are mixed across tasks (\eg, vehicle classes appear in both Task~1 and Task~2), this benchmark introduces inter-task semantic overlap.
\textbf{S-OWODB} (Superclass-Separated) groups all categories within a super-category into a single task, providing a stricter split with no semantic leakage.
Further details on the per-task class assignments, which follow the standard splits established by Gupta \etal~\cite{ore}, are provided in S.Table~\ref{tab:suppl_class_lists}.

\begin{table*}[!htbp]
\caption{Benchmark configuration for M-OWODB and S-OWODB.}
\centering
\resizebox{\textwidth}{!}{%
\setlength{\tabcolsep}{3pt}
\renewcommand{\arraystretch}{1.5}
\begin{tabular}{c|cccc|cccc}
\specialrule{2pt}{0pt}{0pt}
\multirow{2}{*}{} & \multicolumn{4}{c|}{M-OWODB} & \multicolumn{4}{c}{S-OWODB} \\
\cline{2-9}
& Task 1 & Task 2 & Task 3 & Task 4 & Task 1 & Task 2 & Task 3 & Task 4 \\
\specialrule{1pt}{0pt}{0pt}
Classes & VOC Classes & \begin{tabular}[c]{@{}c@{}}Outdoor,\\Accessories,\\Appliances,\\Truck\end{tabular} & \begin{tabular}[c]{@{}c@{}}Sports,\\Food\end{tabular} & \begin{tabular}[c]{@{}c@{}}Electronic,\\Indoor,\\Kitchen,\\Furniture\end{tabular} & \begin{tabular}[c]{@{}c@{}}Animals,\\Person,\\Vehicles\end{tabular} & \begin{tabular}[c]{@{}c@{}}Outdoor,\\Accessories,\\Appliances,\\Furniture\end{tabular} & \begin{tabular}[c]{@{}c@{}}Sports,\\Food\end{tabular} & \begin{tabular}[c]{@{}c@{}}Electronic,\\Indoor,\\Kitchen\end{tabular} \\
\hline
\# of Classes & 20 & 20 & 20 & 20 & 19 & 21 & 20 & 20 \\
\hline
\# of training images & 16,551 & 45,520 & 39,402 & 40,260 & 89,490 & 55,870 & 39,402 & 38,903 \\
\hline
\# of training objects & 47,223 & 113,741 & 114,452 & 138,996 & 421,243 & 163,512 & 114,452 & 160,794 \\
\hline
\# of test images & \multicolumn{4}{c|}{10,246} & \multicolumn{4}{c}{4,952} \\
\hline
\# of test objects & 14,976 & 4,966 & 4,826 & 6,039 & 17,786 & 7,159 & 4,826 & 7,010 \\
\specialrule{2pt}{0pt}{0pt}
\end{tabular}%
}
\label{tab:suppl_dataset}
\end{table*}

\begin{table*}[!htbp]
\caption{Per-task class lists for M-OWODB and S-OWODB.}
\centering
\footnotesize
\setlength{\tabcolsep}{4pt}
\renewcommand{\arraystretch}{1.3}
\begin{tabular}{c|c|p{0.72\textwidth}|c}
\specialrule{1.5pt}{0pt}{0pt}
Benchmark & Task & Classes & \# \\
\specialrule{1pt}{0pt}{0pt}
\multirow{4}{*}[-4em]{\rotatebox{90}{M-OWODB}}
& T1 & aeroplane, bicycle, bird, boat, bottle, bus, car, cat, chair, cow, dining table, dog, horse, motorbike, person, potted plant, sheep, sofa, train, tv monitor & 20 \\
\cline{2-4}
& T2 & truck, traffic light, fire hydrant, stop sign, parking meter, bench, elephant, bear, zebra, giraffe, backpack, umbrella, handbag, tie, suitcase, microwave, oven, toaster, sink, refrigerator & 20 \\
\cline{2-4}
& T3 & frisbee, skis, snowboard, sports ball, kite, baseball bat, baseball glove, skateboard, surfboard, tennis racket, banana, apple, sandwich, orange, broccoli, carrot, hot dog, pizza, donut, cake & 20 \\
\cline{2-4}
& T4 & bed, toilet, laptop, mouse, remote, keyboard, cell phone, book, clock, vase, scissors, teddy bear, hair drier, toothbrush, wine glass, cup, fork, knife, spoon, bowl & 20 \\
\specialrule{1pt}{0pt}{0pt}
\multirow{4}{*}[-4em]{\rotatebox{90}{S-OWODB}}
& T1 & aeroplane, bicycle, bird, boat, bus, car, cat, cow, dog, horse, motorbike, sheep, train, elephant, bear, zebra, giraffe, truck, person & 19 \\
\cline{2-4}
& T2 & traffic light, fire hydrant, stop sign, parking meter, bench, chair, dining table, potted plant, backpack, umbrella, handbag, tie, suitcase, microwave, oven, toaster, sink, refrigerator, bed, toilet, sofa & 21 \\
\cline{2-4}
& T3 & frisbee, skis, snowboard, sports ball, kite, baseball bat, baseball glove, skateboard, surfboard, tennis racket, banana, apple, sandwich, orange, broccoli, carrot, hot dog, pizza, donut, cake & 20 \\
\cline{2-4}
& T4 & laptop, mouse, remote, keyboard, cell phone, book, clock, vase, scissors, teddy bear, hair drier, toothbrush, wine glass, cup, fork, knife, spoon, bowl, tv monitor, bottle & 20 \\
\specialrule{1.5pt}{0pt}{0pt}
\end{tabular}
\label{tab:suppl_class_lists}
\end{table*}

\subsection{Implementation Details}
\label{sec:suppl_impl}

We use YOLO-World-L with a frozen CLIP-ViT-B/32 text encoder ($d = 512$) as the base detector.
All detection-related settings follow the YOLO-World defaults:
input images are resized to $640\times640$;
for post-processing, a score threshold of 0.001 is applied before non-maximum suppression (NMS) with an IoU threshold of 0.7 and up to 300 detections are retained per image;
for GT-to-prediction matching, we employ the TaskAligned assigner with an alignment metric weight of 0.5, an IoU exponent of 6.0, and CIoU as the IoU measure.

Since CAVE operates in a training-free regime---all model parameters remain frozen and no gradient is computed---we make the following modifications to the standard training pipeline:
(1)~all data augmentations (\eg, mosaic, mixup, random flip, and HSV jitter) are removed, so that the training and test pipelines are identical;
(2)~the assigner top-$k$ is set to 1, as there is no need for soft positive assignment;
(3)~the learning rate is 0 and the number of epochs is 1, reducing the ``training'' phase to a single forward pass through the labeled data for collecting sufficient statistics;
and (4)~we use a batch size of 16 on a single RTX~4090 GPU.

\FloatBarrier
\section{Extended Analysis}
\label{sec:suppl_analysis}

\subsection{Cross-Model Generalization}
\label{sec:suppl_model}

S.Table~\ref{tab:suppl_models} evaluates CAVE across different YOLO-World backbones and text encoders on M-OWODB.
We test three model scales---Small (S), Medium (M), and Large (L)---and two CLIP text encoders: ViT-B/32 ($d=512$) and ViT-L/14 ($d=768$).
All configurations use the same hyperparameters ($\tau=0.40$, $\beta=0.30$) without per-model tuning.
The starred configuration (YOLO-World-L with CLIP-ViT-B/32) matches the main paper. CAVE consistently improves Task~4 Known mAP over the zero-shot baseline across model scales and text encoders, indicating that the gain does not hinge on a particular backbone or embedding dimension.

\begin{table*}[!htbp]
\caption{Cross-model generalization on M-OWODB.
$\star$ marks the configuration used in the main paper (YOLO-World-L, CLIP-ViT-B/32).
All variants share the same hyperparameters ($\tau=0.40$, $\beta=0.30$).}
\centering
\resizebox{\textwidth}{!}{%
\setlength{\tabcolsep}{4pt}
\renewcommand{\arraystretch}{1.6}
\begin{tabular}{l|l|cgy|cgy|cgy|c}
\specialrule{2pt}{0pt}{0pt}
& & \multicolumn{3}{c|}{Task 1} & \multicolumn{3}{c|}{Task 2} & \multicolumn{3}{c|}{Task 3} & Task 4 \\
\specialrule{1pt}{0pt}{0pt}
Model & Method & \renewcommand{\arraystretch}{1.2}{\begin{tabular}[c]{@{}c@{}}Known\\mAP\end{tabular}} & U-Rec & H-Score & \renewcommand{\arraystretch}{1.2}{\begin{tabular}[c]{@{}c@{}}Known\\mAP\end{tabular}} & U-Rec & H-Score & \renewcommand{\arraystretch}{1.2}{\begin{tabular}[c]{@{}c@{}}Known\\mAP\end{tabular}} & U-Rec & H-Score & \renewcommand{\arraystretch}{1.2}{\begin{tabular}[c]{@{}c@{}}Known\\mAP\end{tabular}} \\
\hline
\multirow{2}{*}{\shortstack[l]{YOLO-World-S\\CLIP-ViT-B/32}}
& Zero-shot & 68.3 & -- & -- & 58.2 & -- & -- & 53.1 & -- & -- & 48.2 \\
& \textbf{CAVE}      & \textbf{69.3} & 77.9 & 73.3 & \textbf{59.3} & 79.6 & 68.0 & \textbf{53.3} & 79.0 & 63.7 & \textbf{49.2} \\
\hline
\multirow{2}{*}{\shortstack[l]{YOLO-World-M\\CLIP-ViT-B/32}}
& Zero-shot & 74.0 & -- & -- & 63.5 & -- & -- & 58.8 & -- & -- & 54.3 \\
& \textbf{CAVE}      & 73.9 & 75.7 & 74.8 & \textbf{64.4} & 79.8 & 71.3 & \textbf{59.1} & 79.7 & 67.9 & \textbf{55.6} \\
\hline
\multirow{2}{*}{\shortstack[l]{\textbf{YOLO-World-L}$^{\star}$\\\textbf{CLIP-ViT-B/32}}}
& Zero-shot & 74.7 & -- & -- & 65.1 & -- & -- & 60.8 & -- & -- & 56.5 \\
& \textbf{CAVE}      & \textbf{75.1} & \textbf{75.7} & \textbf{75.4} & \textbf{65.8} & \textbf{79.6} & \textbf{72.0} & \textbf{61.3} & \textbf{81.0} & \textbf{69.8} & \textbf{57.8} \\
\hline
\multirow{2}{*}{\shortstack[l]{YOLO-World-L\\CLIP-ViT-L/14}}
& Zero-shot & 73.5 & -- & -- & 65.1 & -- & -- & 61.1 & -- & -- & 56.7 \\
& \textbf{CAVE}      & \textbf{73.9} & 72.4 & 73.1 & \textbf{66.1} & 76.0 & 70.7 & \textbf{61.9} & 75.6 & 68.1 & \textbf{58.1} \\
\specialrule{2pt}{0pt}{0pt}
\end{tabular}%
}
\label{tab:suppl_models}
\end{table*}

\subsection{Cross-VLOD Generalization}
\label{sec:suppl_gdino}

To verify that CAVE is not tied to a specific VLOD architecture, we additionally port it to Grounding DINO~\cite{gdino}, a DETR-style transformer detector with a BERT text encoder---structurally distinct from YOLO-World's CNN-based dense detector with a CLIP text encoder.
The same prototype-bank, attribute-vocabulary, and AOS modules are reused without modification; only the host-detector adaptation layer (text-feature injection and proposal embedding extraction) is re-implemented.
S.Table~\ref{tab:suppl_gdino} reports M-OWODB results for Grounding DINO Base under identical hyperparameters ($\tau=0.40$, $\beta=0.30$), validating that the gains observed with YOLO-World transfer to a structurally distinct VLOD family.

\begin{table*}[!htbp]
\caption{Cross-VLOD generalization on M-OWODB. CAVE applied to Grounding DINO Base under the same hyperparameters as the main paper ($\tau=0.40$, $\beta=0.30$).}
\centering
\resizebox{\textwidth}{!}{%
\setlength{\tabcolsep}{4pt}
\renewcommand{\arraystretch}{1.6}
\begin{tabular}{l|l|cgy|cgy|cgy|c}
\specialrule{2pt}{0pt}{0pt}
& & \multicolumn{3}{c|}{Task 1} & \multicolumn{3}{c|}{Task 2} & \multicolumn{3}{c|}{Task 3} & Task 4 \\
\specialrule{1pt}{0pt}{0pt}
Model & Method & \renewcommand{\arraystretch}{1.2}{\begin{tabular}[c]{@{}c@{}}Known\\mAP\end{tabular}} & U-Rec & H-Score & \renewcommand{\arraystretch}{1.2}{\begin{tabular}[c]{@{}c@{}}Known\\mAP\end{tabular}} & U-Rec & H-Score & \renewcommand{\arraystretch}{1.2}{\begin{tabular}[c]{@{}c@{}}Known\\mAP\end{tabular}} & U-Rec & H-Score & \renewcommand{\arraystretch}{1.2}{\begin{tabular}[c]{@{}c@{}}Known\\mAP\end{tabular}} \\
\hline
\multirow{2}{*}{Grounding DINO}
& Zero-shot & 69.4 & -- & -- & 63.8 & -- & -- & 63.6 & -- & -- & 59.9 \\
& \textbf{CAVE}      & \textbf{69.8} & 64.1 & 66.8 & \textbf{64.8} & 59.2 & 61.9 & \textbf{64.4} & 66.1 & 65.2 & \textbf{61.3} \\
\specialrule{2pt}{0pt}{0pt}
\end{tabular}%
}
\label{tab:suppl_gdino}
\end{table*}

\subsection{Extended Embedding Composition Analysis}
\label{sec:suppl_embed_composition}

S.Table~\ref{tab:suppl_embed_tau} extends the embedding ablation (\cref{tab:ablation} in the main paper) by crossing three embedding configurations with four clustering thresholds $\tau$.
Across all $\tau$ values, the unified representation ($D=d+N_a$) consistently achieves the highest Task~4 Known mAP, confirming that the advantage of combining visual and attribute embeddings is not an artifact of a particular $\tau$ setting.

\begin{table}[!htbp]
\caption{Known mAP (AP$_{50}$) on M-OWODB across embedding configurations and clustering thresholds $\tau$ ($\beta=0.30$).
\textbf{Bold} indicates the best per $\tau$. $\star$ denotes the setting reported in the main paper.}
\centering
\small
\setlength{\tabcolsep}{4pt}
\renewcommand{\arraystretch}{1.2}
\begin{tabular}{c|l|cccy}
\specialrule{1.5pt}{0pt}{0pt}
$\tau$ & Embedding & T1 mAP & T2 mAP & T3 mAP & T4 mAP \\
\specialrule{1pt}{0pt}{0pt}
\multirow{3}{*}{0.30}
& Attribute only  & \textbf{75.0} & 65.6 & 61.0 & 57.4 \\
& Visual only       & 74.8 & 65.2 & 60.7 & 56.7 \\
& \textbf{Unified} & \textbf{75.0} & \textbf{65.7} & \textbf{61.1} & \textbf{57.5} \\
\hline
\multirow{3}{*}{$\mathbf{0.40}^{\star}$}
& Attribute only  & \textbf{75.1} & 65.7 & 61.1 & 57.6 \\
& Visual only       & 74.9 & 65.3 & 60.7 & 56.8 \\
& \textbf{Unified} & \textbf{75.1} & \textbf{65.8} & \textbf{61.3} & \textbf{57.8} \\
\hline
\multirow{3}{*}{0.50}
& Attribute only  & 74.9 & 65.6 & 60.9 & 57.4 \\
& Visual only       & 74.7 & 65.2 & 60.5 & 56.6 \\
& \textbf{Unified} & \textbf{75.0} & \textbf{65.7} & \textbf{61.0} & \textbf{57.5} \\
\hline
\multirow{3}{*}{0.60}
& Attribute only  & 74.8 & 65.4 & 60.8 & 57.2 \\
& Visual only       & 74.6 & 65.0 & 60.4 & 56.4 \\
& \textbf{Unified} & \textbf{74.9} & \textbf{65.5} & \textbf{60.9} & \textbf{57.3} \\
\specialrule{1.5pt}{0pt}{0pt}
\end{tabular}
\label{tab:suppl_embed_tau}
\end{table}

\FloatBarrier
\section{Computational Cost Analysis}
\label{sec:suppl_cost}

S.Table~\ref{tab:suppl_cost_summary} summarizes the cost comparison between CAVE and the OW-OVD baseline; the subsections below break down each component.

\begin{table}[!htbp]
\caption{Cost summary on M-OWODB Task~1. CAVE's training-free adaptation completes in less time than a single OW-OVD epoch and uses less than half the VRAM, while adding only $\sim$0.5\% of the base detector's parameters and incurring $\sim$5\% inference overhead.}
\centering
\footnotesize
\setlength{\tabcolsep}{5pt}
\renewcommand{\arraystretch}{1.15}
\begin{tabular}{l|c|c|c}
\specialrule{1.5pt}{0pt}{0pt}
& \textbf{CAVE (Ours)} & \textbf{OW-OVD baseline} & \textbf{Ratio} \\
\specialrule{1pt}{0pt}{0pt}
Per-epoch time       & 75.7\,s               & 696.6\,s              & ${\sim}9.2\times$ slower \\
Total wall clock     & \textbf{75.7\,s}      & \textbf{${\sim}$7.7\,h} (40 epochs) & ${\sim}368\times$ slower \\
GPU VRAM             & 2{,}498\,MB           & 5{,}261\,MB           & ${\sim}2.1\times$ more \\
Added memory         & ${\sim}2.3$\,MB (${\sim}0.5\%$) & ${\sim}4.2$\,MB (${\sim}1.0\%$) & ${\sim}1.8\times$ more \\
Inference            & 88.3\,FPS (${\sim}5\%$ overhead) & --- & --- \\
\specialrule{1.5pt}{0pt}{0pt}
\end{tabular}
\label{tab:suppl_cost_summary}
\end{table}

\subsection{Training vs.\ Training-Free Cost}
\label{sec:suppl_cost_adapt}

We compare CAVE against OW-OVD, a prompt-tuning baseline, on Task~1 of M-OWODB.
Being training-free, CAVE only performs a single data-collection pass over the training set, completing in 75.7\,s (${\sim}$1.3\,min) with 2{,}498\,MB GPU VRAM.
This pass is lightweight by design: DP-vMF-means compares each foreground embedding only with the $J_c$ prototypes of its class at $O(J_c D)$, so the whole pass costs $O(N_\text{fg}\bar{J}D)$ ($\bar{J}=3.8$) with no re-assignment or second pass.
OW-OVD, by contrast, runs 40 epochs of prompt tuning at 696.6\,s (${\sim}$11.6\,min) per epoch and 5{,}261\,MB VRAM---a single epoch alone is ${\sim}9.2\times$ slower than CAVE's full pass, and the full 40-epoch run takes ${\sim}$7.7 hours, ${\sim}368\times$ longer.

\subsection{Deployment Overhead}
\label{sec:suppl_cost_infer}

\noindent\textbf{Additional memory.}
CAVE stores the adjacency matrix $\mathbf{A} \in \mathbb{R}^{N_a \times N_a}$ and per-class sufficient statistics (directional sums $\mathbf{S}_{c,k} \in \mathbb{R}^{d + N_a}$ and counts $N_{c,k}$) on top of the pre-trained detector.
The total number of additional float32 elements is:
\begin{equation*}
    M_{\text{add}} = \underbrace{N_a^2}_{\text{adjacency}} \;+\; \underbrace{C_t \bar{J}\,(d + N_a + 1)}_{\text{prototypes}},
\end{equation*}
where $N_a$ is the attribute vocabulary size, $d$ the visual embedding dimension, $C_t$ the number of known classes, and $\bar{J}$ the average number of prototypes per class.
In our setting ($N_a = 512$, $d = 512$, $C_t = 80$, $\bar{J} = 3.8$), this amounts to 2.3\,MB (${\sim}0.5$\% of the 424\,MB YOLO-World-L model).
For comparison, OW-OVD persistently stores per-class learnable text embeddings ($C_t \times d$, $\sim$0.16\,MB at $C_t = 80$) and a pool of selected attribute embeddings ($\sim$25 per class, $\sim$4\,MB), totaling ${\sim}4.2$\,MB---also negligible relative to the base detector but ${\sim}1.8\times$ larger than CAVE's footprint.

\noindent\textbf{Runtime.}
On the M-OWODB test set (9{,}119 unique images after deduplication), the zero-shot baseline runs at 92.9\,FPS (98.1\,s), while CAVE achieves 88.3\,FPS (103.3\,s), an overhead of ${\sim}0.57$\,ms per image (${\sim}5$\%).
This confirms that CAVE can endow a pre-trained VLOD with open-world detection capability without any training and at negligible inference overhead.

\FloatBarrier
\section{Qualitative Results}
\label{sec:suppl_qualitative}

\subsection{Incremental Open-World Detection}
\label{sec:suppl_qual_task}

\begin{figure*}[!htbp]
\centering
\begin{subfigure}[t]{0.32\linewidth}
    \includegraphics[width=\linewidth]{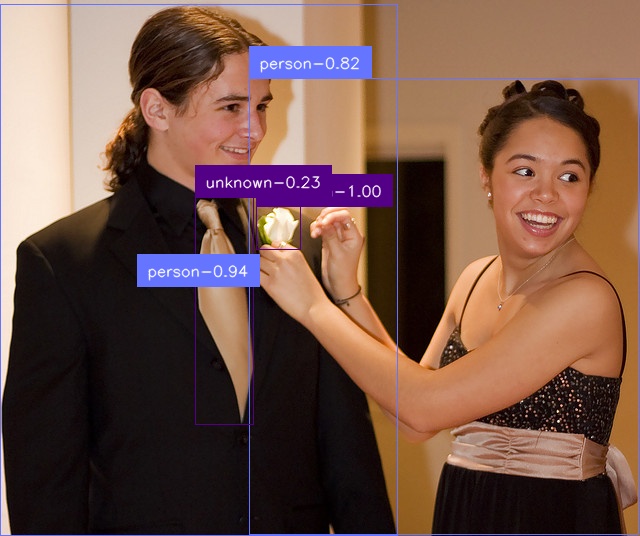}
    \caption{Task~1: \emph{tie} is unknown}
\end{subfigure}\hfill
\begin{subfigure}[t]{0.32\linewidth}
    \includegraphics[width=\linewidth]{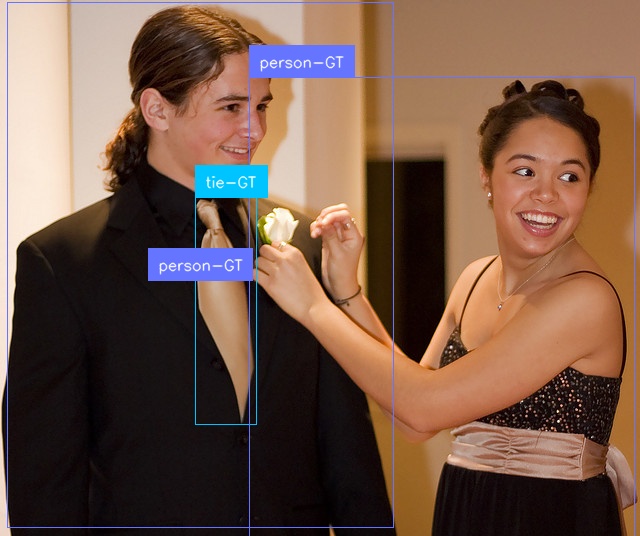}
    \caption{Ground truth}
\end{subfigure}\hfill
\begin{subfigure}[t]{0.32\linewidth}
    \includegraphics[width=\linewidth]{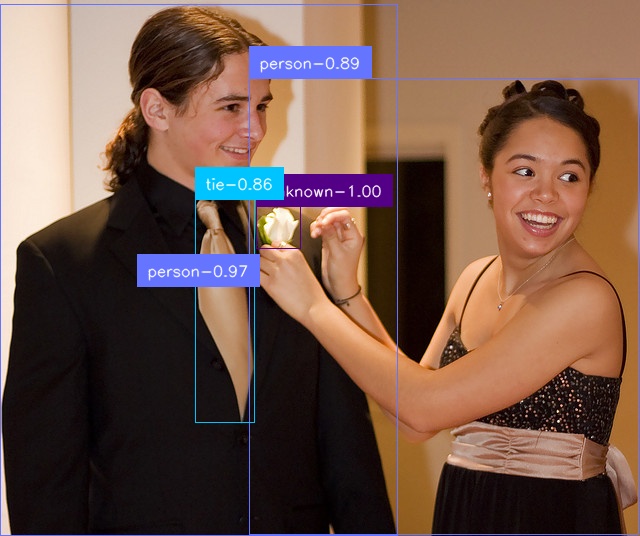}
    \caption{Task~2: \emph{tie} is known}
\end{subfigure}
\caption{Incremental open-world detection on M-OWODB.
As the task vocabulary grows from Task~1 (a) to Task~2 (c), the previously unknown \emph{tie} is recognized as known, while the boutonnière---absent from all tasks---remains correctly flagged as unknown.}
\label{fig:sup_qual_task}
\end{figure*}

S.Figure~\ref{fig:sup_qual_task} demonstrates the open-world detection behavior across incremental tasks.
At Task~1, the detector recognizes two \emph{person} instances and flags the necktie as unknown (score 0.23), since \emph{tie} has not yet been introduced.
At Task~2, \emph{tie} enters the known vocabulary, and the model now correctly classifies it with high confidence (0.86).
Meanwhile, the boutonnière---which never appears in any task vocabulary---remains unknown throughout, showing that the model successfully distinguishes truly novel objects from incrementally learned ones.

\subsection{Attribute Activation Examples}
\label{sec:suppl_qual_attr}

\begin{figure*}[!htbp]
\centering
\begin{subfigure}[t]{0.48\linewidth}
    \includegraphics[width=\linewidth]{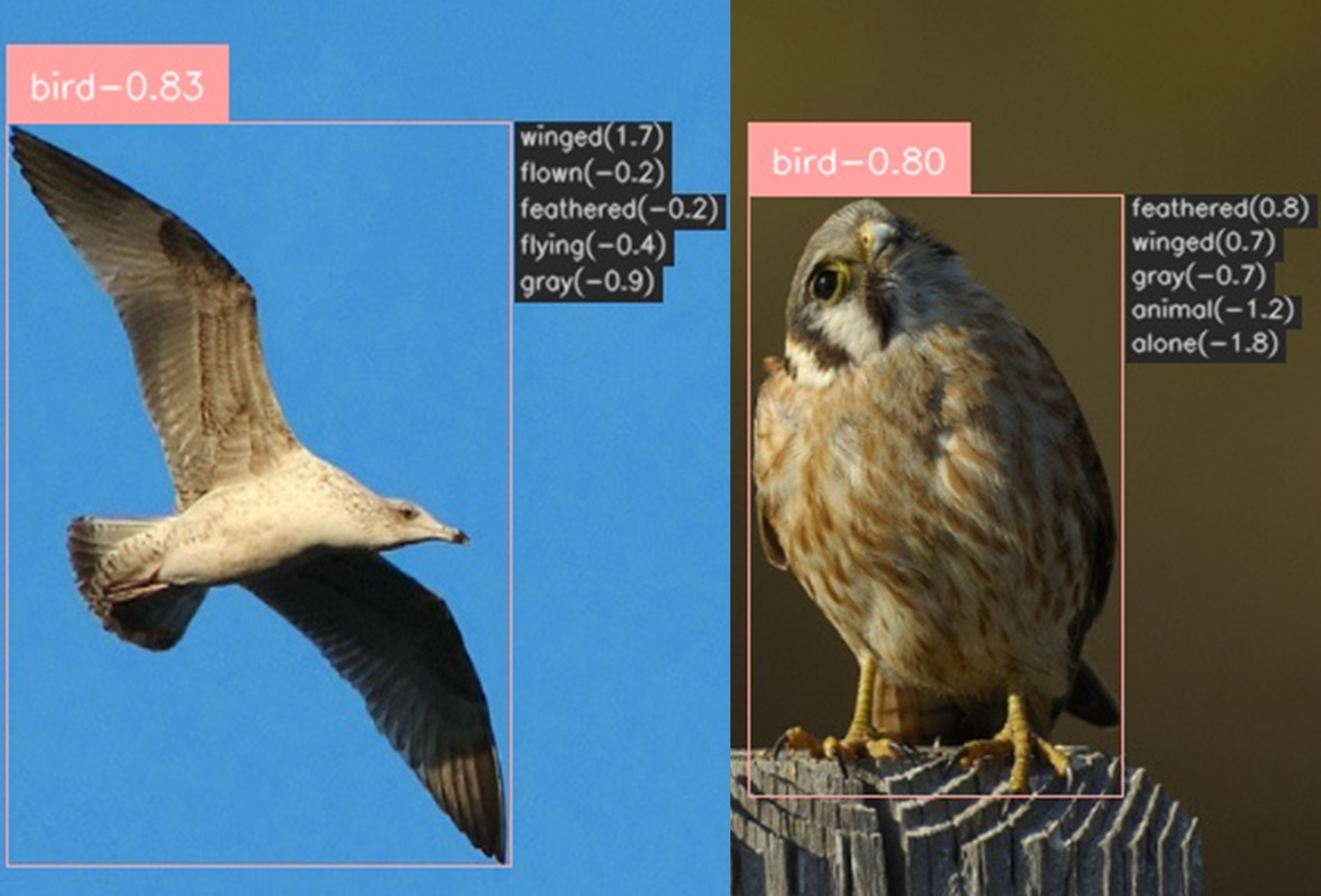}
    \caption{\texttt{flying}, \texttt{winged} (left bird) vs.\ \texttt{feathered}, \texttt{alone} (right bird).}
\end{subfigure}\hfill
\begin{subfigure}[t]{0.48\linewidth}
    \includegraphics[width=\linewidth]{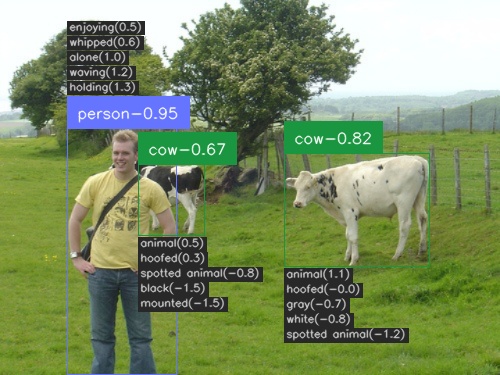}
    \caption{\texttt{black}, \texttt{spotted animal} (left cow) vs.\ \texttt{white}, \texttt{gray} (right cow).}
\end{subfigure}
\caption{Per-detection attribute activations at Task~1.
Each box displays the top-5 attribute logits.
Instances of the same class exhibit distinct activation profiles depending on appearance, pose, and context, demonstrating that the attribute branch captures intra-class diversity without training.}
\label{fig:sup_qual_attr}
\end{figure*}

S.Figure~\ref{fig:sup_qual_attr} visualizes the top-5 attribute logits for individual detections.
In (a), two birds of the same class show distinct activations: the flying gull triggers \texttt{winged}, \texttt{flying}, while the perched falcon highlights \texttt{feathered}, \texttt{alone}.
In (b), two cows in the same image are distinguished by \texttt{black}, \texttt{spotted animal} (left) vs.\ \texttt{white}, \texttt{gray} (right).
These examples show that the attribute branch captures meaningful intra-class diversity and provides interpretable per-detection evidence without any training.

\subsection{Unknown Detection Examples}
\label{sec:suppl_qual_unknown}

\begin{figure*}[!htbp]
\centering
\setlength{\tabcolsep}{1pt}%
\begin{subfigure}[t]{0.33\linewidth}
    \includegraphics[width=\linewidth,trim=10 10 10 10,clip]{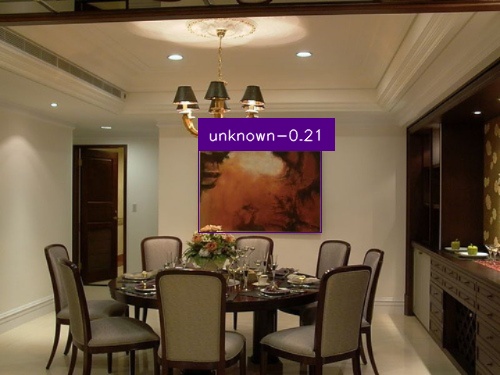}
    \caption{Scene~1: $O_\text{sc}$ only}
\end{subfigure}\hfill
\begin{subfigure}[t]{0.33\linewidth}
    \includegraphics[width=\linewidth,trim=10 10 10 10,clip]{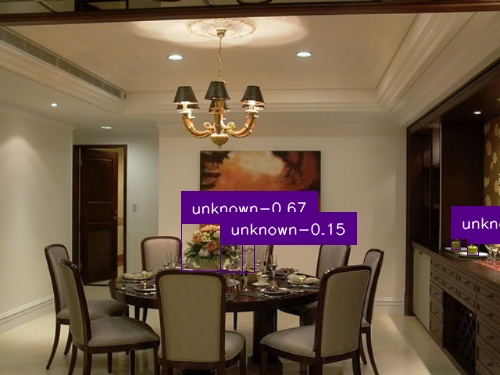}
    \caption{Scene~1: $O_\text{co}$ only}
\end{subfigure}\hfill
\begin{subfigure}[t]{0.33\linewidth}
    \includegraphics[width=\linewidth,trim=10 10 10 10,clip]{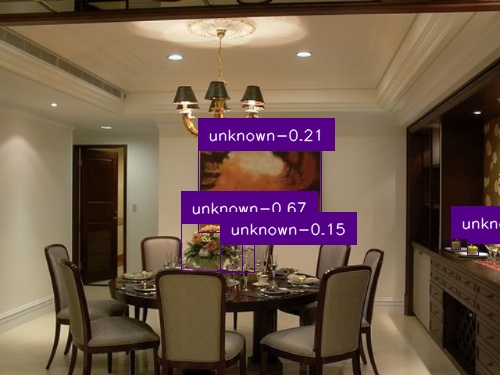}
    \caption{Scene~1: AOS}
\end{subfigure}

\begin{subfigure}[t]{0.33\linewidth}
    \includegraphics[width=\linewidth,trim=10 10 10 10,clip]{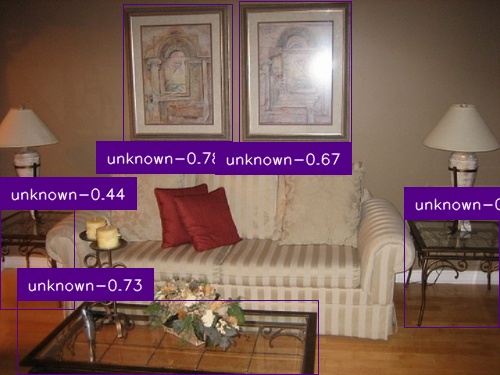}
    \caption{Scene~2: $O_\text{sc}$ only}
\end{subfigure}\hfill
\begin{subfigure}[t]{0.33\linewidth}
    \includegraphics[width=\linewidth,trim=10 10 10 10,clip]{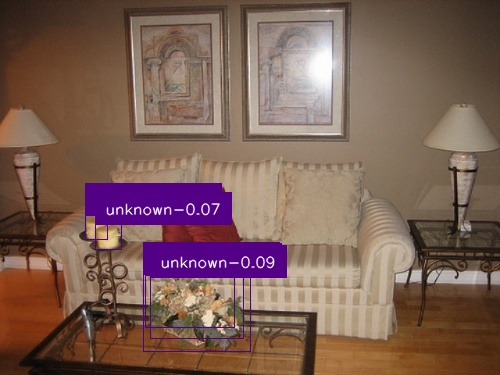}
    \caption{Scene~2: $O_\text{co}$ only}
\end{subfigure}\hfill
\begin{subfigure}[t]{0.33\linewidth}
    \includegraphics[width=\linewidth,trim=10 10 10 10,clip]{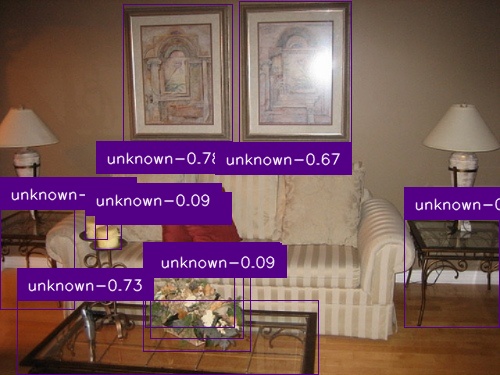}
    \caption{Scene~2: AOS}
\end{subfigure}

\caption{AOS components ($O_\text{sc}$, $O_\text{co}$) and their maximum on two M-OWODB Task~1 scenes.}
\label{fig:sup_qual_unknown}
\end{figure*}

The main paper compares $O_\text{sc}$ and $O_\text{co}$ individually.
Here we additionally show the combined Attribute Objectness Score (AOS) output ($\max(O_\text{sc},\, O_\text{co})$), which is the signal actually used for unknown detection.
S.Figure~\ref{fig:sup_qual_unknown} visualizes all three signals side by side on two M-OWODB Task~1 scenes; known classes (\emph{dining table}, \emph{chair}, \emph{sofa}) are omitted for clarity.
The two component signals are complementary: $O_\text{sc}$ (panels a, d) responds to objects with strong categorical identity such as painting and glass table, while $O_\text{co}$ (panels b, e) captures objects that lack clear categorical identity but exhibit salient attribute patterns---including small or ambiguous objects such as flower arrangements and candles.
By taking the per-proposal maximum of the two, the combined AOS (panels c, f) recovers detections from both signals and yields broader unknown coverage than either component alone, validating the design choice in Sec.~3.5 of the main paper.

\FloatBarrier
\section{Additional Analyses}
\label{sec:suppl_more}

\subsection{Held-out Selection of $\beta$}
\label{sec:suppl_beta_heldout}

To further validate the choice of $\beta$, we build a validation split: at each task, the task's own training images are split 9:1 into a fit part and a held-out part, the adaptation runs on the fit part alone, and $\beta$ is swept on the held-out part, keeping the value with the highest known AP$_{50}$.
We repeat the whole procedure with three seeds.
As shown in S.Table~\ref{tab:suppl_beta_heldout}, all three seeds select a value within 0.04 of $\beta=0.30$, and validation mAP is flat in this range (55.2, 55.2, and 55.0 at Task~4 for $\beta=0.25$, $0.30$, and $0.35$).

\begin{table}[!htbp]
\caption{$\beta$ selected on the held-out split (averaged over the four tasks) on M-OWODB.}
\centering
\small
\renewcommand{\arraystretch}{1.2}
\begin{tabular}{l|ccc}
\specialrule{1.5pt}{0pt}{0pt}
 & Seed 1 & Seed 2 & Seed 3 \\
\specialrule{1pt}{0pt}{0pt}
Selected $\beta$ & 0.34 & 0.30 & 0.28 \\
\specialrule{1.5pt}{0pt}{0pt}
\end{tabular}
\label{tab:suppl_beta_heldout}
\end{table}

\subsection{Comparison with Simple Alternatives}
\label{sec:suppl_controls}

S.Table~\ref{tab:suppl_controls} replaces DP-vMF clustering and MAS with simpler ways of using the same unified embedding $E_\text{uni}$ while keeping the text-score fusion fixed.
CAVE outperforms every alternative, including kNN with 70 exemplars per class, which stores ten times more state.
The density-based methods must hold the raw points in memory and need one to three orders of magnitude more memory than CAVE, which stores only $(\mathbf{S}_{c,k}, N_{c,k})$.

\begin{table}[!htbp]
\caption{Simple alternatives to DP-vMF + MAS on M-OWODB Task~4 (known AP$_{50}$ and peak memory of the adaptation state).}
\centering
\small
\renewcommand{\arraystretch}{1.2}
\begin{tabular}{l|l|y|c}
\specialrule{1.5pt}{0pt}{0pt}
Method & Detail & Known mAP & Peak memory \\
\specialrule{1pt}{0pt}{0pt}
Zero-shot (text scores only) & -- & 56.5 & -- \\
\hline
Single centroid & all 394k points & 56.9 & 0.3\,MB \\
K-means ($K$=2 / 3 / 5) & all 394k points & 56.9 / 56.9 / 56.9 & 241\,MB \\
DBSCAN~\cite{dbscan} & $\epsilon=0.05$, all 394k points & 56.6 & 1{,}483\,MB \\
HDBSCAN~\cite{hdbscan} & 1{,}000 points per class & 56.8 & 267\,MB \\
FINCH~\cite{finch} & 20{,}000 points per class & 56.9 & 4{,}447\,MB \\
Linear probe & cosine to the probe direction & 56.5 & -- \\
kNN & 70 exemplars per class & 57.4 & 23\,MB \\
\hline
DP-vMF & -- & 56.9 & 2.0\,MB \\
\textbf{DP-vMF + MAS (CAVE)} & -- & \textbf{57.8} & 2.0\,MB \\
\specialrule{1.5pt}{0pt}{0pt}
\end{tabular}
\label{tab:suppl_controls}
\end{table}

\subsection{Unknown Ground Truth and U-mAP}
\label{sec:suppl_umap_gt}

As new classes become known, fewer classes remain unknown, so the unknown ground truth shrinks with each task.
In addition, many unannotated unknown objects are still detected in practice and counted as false positives, which keeps U-mAP low for all methods.
S.Table~\ref{tab:suppl_umap_gt} shows that the number of unknown ground-truth boxes falls by 62\% from Task~1 to Task~3, while CAVE's U-mAP falls by 48\%; the decline in U-mAP therefore mainly reflects the smaller unknown set, and CAVE keeps more than twice the U-mAP of OW-OVD at every task.

\begin{table}[!htbp]
\caption{Unknown ground truth and U-mAP on the M-OWODB test split.}
\centering
\small
\renewcommand{\arraystretch}{1.2}
\begin{tabular}{l|ccc}
\specialrule{1.5pt}{0pt}{0pt}
 & Task~1 & Task~2 & Task~3 \\
\specialrule{1pt}{0pt}{0pt}
Unknown classes & 60 & 40 & 20 \\
Unknown ground-truth boxes & 15{,}831 & 10{,}865 & 6{,}039 \\
\hline
U-mAP, OW-OVD~\cite{owovd} & 8.6 & 4.3 & 4.0 \\
\textbf{U-mAP, CAVE} & \textbf{18.2} & \textbf{14.9} & \textbf{9.4} \\
\specialrule{1.5pt}{0pt}{0pt}
\end{tabular}
\label{tab:suppl_umap_gt}
\end{table}

\subsection{Per-Class Contribution of the Two Embeddings}
\label{sec:suppl_perclass}

\Cref{tab:ablation} of the main paper reports class averages, which hide how differently the two embeddings behave across classes.
S.Table~\ref{tab:suppl_perclass} compares attribute-only and visual-only prototypes class by class at Task~4 over all 80 known classes, counting a class as tied when the two are within 0.05.
On both benchmarks, each embedding leads on a substantial and largely disjoint set of classes, so the two are complementary, and S.Table~\ref{tab:suppl_composition} shows that their combination is best on both.
Since the unknown score depends on the known side only through the factor $1-\max_c P_\text{fused}$, unknown recall is the same to within 0.1 across the three compositions (S.Table~\ref{tab:suppl_composition_urec}).

\begin{table}[!htbp]
\caption{Per-class comparison of attribute-only and visual-only prototypes at Task~4 (known AP$_{50}$ margin).}
\centering
\small
\setlength{\tabcolsep}{4pt}
\renewcommand{\arraystretch}{1.2}
\begin{tabular}{l|l|ccc}
\specialrule{1.5pt}{0pt}{0pt}
 & & Attribute stronger & Visual stronger & Tied \\
\specialrule{1pt}{0pt}{0pt}
\multirow{3}{*}{M-OWODB} & Classes & 51 & 24 & 5 \\
 & Mean margin & +1.6 & +1.0 & -- \\
 & Largest margins & \emph{sports ball} +8.7, \emph{book} +6.7 & \emph{apple} +4.4, \emph{kite} +3.1 & -- \\
\hline
\multirow{3}{*}{V3-OWODB} & Classes & 41 & 20 & 19 \\
 & Mean margin & +3.9 & +0.8 & -- \\
 & Largest margins & \emph{bowling} +37.4, \emph{coscoroba} +18.0 & \emph{whisky} +5.3, \emph{vodka} +2.5 & -- \\
\specialrule{1.5pt}{0pt}{0pt}
\end{tabular}
\label{tab:suppl_perclass}
\end{table}

\begin{table}[!htbp]
\begin{minipage}[t]{0.52\linewidth}
\centering
\caption{Task~4 known AP$_{50}$ by embedding composition.}
\resizebox{\linewidth}{!}{%
\begin{tabular}{l|cccy}
\specialrule{1.5pt}{0pt}{0pt}
 & Zero-shot & Attribute & Visual & \textbf{Unified} \\
\specialrule{1pt}{0pt}{0pt}
M-OWODB & 56.5 & 57.6 & 56.8 & \textbf{57.8} \\
V3-OWODB & 10.0 & 12.8 & 11.1 & \textbf{13.2} \\
\specialrule{1.5pt}{0pt}{0pt}
\end{tabular}}
\label{tab:suppl_composition}
\end{minipage}\hfill
\begin{minipage}[t]{0.44\linewidth}
\centering
\caption{U-Recall on M-OWODB by embedding composition.}
\resizebox{\linewidth}{!}{%
\begin{tabular}{l|ccc}
\specialrule{1.5pt}{0pt}{0pt}
 & Task~1 & Task~2 & Task~3 \\
\specialrule{1pt}{0pt}{0pt}
Attribute only & 75.8 & 79.6 & 81.1 \\
Visual only & 75.7 & 79.6 & 81.0 \\
\textbf{Unified} & 75.7 & 79.6 & 81.0 \\
\specialrule{1.5pt}{0pt}{0pt}
\end{tabular}}
\label{tab:suppl_composition_urec}
\end{minipage}
\end{table}

\subsection{Adaptation on Predicted Boxes}
\label{sec:suppl_predbox}

The main experiments adapt on the dataset's ground-truth boxes, as prior OWOD work does.
To test adaptation without them, the detector is run over the training split, every predicted box above 0.1 confidence is kept as predicted, and the ground truth is used only to assign a class to each kept box, which is what a user labeling the model's own detections would supply.
As shown in S.Table~\ref{tab:suppl_predbox}, CAVE stays within 0.5 known mAP of the ground-truth setting at every task, so it does not depend on ground-truth boxes.

\begin{table}[!htbp]
\caption{Known AP$_{50}$ on M-OWODB when CAVE adapts on ground-truth \vs predicted boxes.}
\centering
\small
\renewcommand{\arraystretch}{1.2}
\begin{tabular}{l|cccy}
\specialrule{1.5pt}{0pt}{0pt}
Adaptation boxes & Task~1 & Task~2 & Task~3 & Task~4 \\
\specialrule{1pt}{0pt}{0pt}
Ground truth (main paper) & 75.1 & 65.8 & 61.3 & 57.8 \\
Predicted & 74.8 & 65.6 & 60.8 & 57.7 \\
\specialrule{1.5pt}{0pt}{0pt}
\end{tabular}
\label{tab:suppl_predbox}
\end{table}

\subsection{Further Notes on Scoring}
\label{sec:suppl_scoring_notes}

\paragraph{PPMI and unknown recall.}
In \cref{tab:unk_ablation} of the main paper, adding PPMI nearly doubles U-mAP while U-Recall stays within 0.1.
Common attributes such as \emph{round} and \emph{black} fire on almost any object and co-occur with everything by chance; PPMI removes these chance associations from the propagation graph, which raises U-mAP from 10.6 to 18.2 at Task~1 and from 4.3 to 9.4 at Task~3.

\paragraph{Robustness of the calibration.}
The $z$-score calibration (\cref{eq:calibration}) does not estimate a per-class distribution; it is a single affine map, computed over all proposals and known classes in the image, that places the MAS logits on the range of the text logits.
It therefore leaves the ordering of MAS scores unchanged and does not depend on how many proposals match a given class.

\FloatBarrier
\section{Additional Benchmarks}
\label{sec:suppl_new_bench}

\subsection{V3-OWODB}
\label{sec:suppl_v3}

To evaluate CAVE beyond COCO categories, we build V3-OWODB from V3Det~\cite{v3det}, a detection dataset with 13{,}204 categories that do not overlap COCO's and are fine-grained (\eg, \emph{daisy}, \emph{red paper lantern}, \emph{rollerball pen}).
It introduces 80 known classes over four tasks, and every V3Det category outside the known classes remains unknown, so unknown detection is also evaluated at Task~4.
Results are reported in \cref{tab:new_bench} of the main paper; CAVE improves known mAP over the zero-shot VLOD at every task while keeping U-Recall above 68.

\subsection{RS-OWODB}
\label{sec:suppl_rs}

To test imagery other than natural photographs, we build RS-OWODB on the optical remote-sensing dataset DIOR~\cite{dior}, following the M-OWODB protocol.
The 20 DIOR classes are divided into four tasks of five classes each (S.Table~\ref{tab:suppl_rs_split}); at each task, only the classes introduced so far are known and every remaining class is evaluated as unknown.
The four tasks share a single test set of 11{,}738 images.

\begin{table}[!htbp]
\caption{RS-OWODB task split.}
\centering
\small
\renewcommand{\arraystretch}{1.2}
\begin{tabular}{c|l|c}
\specialrule{1.5pt}{0pt}{0pt}
Task & Known classes introduced & Train images \\
\specialrule{1pt}{0pt}{0pt}
T1 & baseball field, dam, ground track field, stadium, vehicle & 5{,}394 \\
T2 & basketball court, expressway service area, harbor, storage tank, windmill & 3{,}445 \\
T3 & airplane, bridge, expressway toll station, overpass, tennis court & 4{,}111 \\
T4 & airport, chimney, golf field, ship, train station & 3{,}247 \\
\specialrule{1.5pt}{0pt}{0pt}
\end{tabular}
\label{tab:suppl_rs_split}
\end{table}

Since the YOLO-World detector used throughout the paper is pretrained on natural images, we pretrain a base detector with the same architecture on LAE-1M~\cite{lae}, a remote-sensing detection dataset, using AdamW with a learning rate of $5\times10^{-4}$, weight decay of 0.02, and batch size of 64 for 40 epochs.
CAVE uses the hyperparameters of the main paper; only the superclass entries of the attribute vocabulary are replaced with domain terms (\emph{aerial object}, \emph{ground object}, \emph{sea object}, \emph{industrial structure}, \emph{field planar}, \emph{site infrastructure}).
As reported in \cref{tab:new_bench} of the main paper, CAVE improves Task~4 known mAP by +2.6 and reaches 84--88 U-Recall, comparable to the main benchmarks.

\clearpage
\section*{NeurIPS Paper Checklist}

\begin{enumerate}

\item {\bf Claims}
    \item[] Question: Do the main claims made in the abstract and introduction accurately reflect the paper's contributions and scope?
    \item[] Answer: \answerYes{}
    \item[] Justification: The abstract and introduction clearly state our three contributions (training-free OWOD formulation, CAVE with MAS for known detection, AOS for unknown detection) and the quantitative claims (+16.2 known mAP, +28.0 U-Recall on M-OWODB), all supported by experiments in Sec.~4.

\item {\bf Limitations}
    \item[] Question: Does the paper discuss the limitations of the work performed by the authors?
    \item[] Answer: \answerYes{}
    \item[] Justification: A dedicated \emph{Limitations} paragraph in the conclusion (Sec.~5) discusses the dependence on VAW/GoldG-derived attribute vocabulary and reduced effectiveness on out-of-distribution domains (e.g., medical, remote sensing) without domain-specific vocabulary curation.

\item {\bf Theory assumptions and proofs}
    \item[] Question: For each theoretical result, does the paper provide the full set of assumptions and a complete (and correct) proof?
    \item[] Answer: \answerNA{}
    \item[] Justification: The paper presents an empirical method without formal theoretical results requiring proofs.

    \item {\bf Experimental result reproducibility}
    \item[] Question: Does the paper fully disclose all the information needed to reproduce the main experimental results of the paper to the extent that it affects the main claims and/or conclusions of the paper (regardless of whether the code and data are provided or not)?
    \item[] Answer: \answerYes{}
    \item[] Justification: Sec.~4.1 and Sec.~B of the supplementary fully specify the base detector (YOLO-World-L, CLIP-ViT-B/32), hyperparameters ($\beta=0.30$, $\tau=0.40$), benchmarks (M-OWODB, S-OWODB with per-task class lists), and pipeline modifications (frozen weights, learning rate $0$, batch size $16$, single forward pass). The attribute vocabulary construction is detailed in Sec.~A of the supplementary.

\item {\bf Open access to data and code}
    \item[] Question: Does the paper provide open access to the data and code, with sufficient instructions to faithfully reproduce the main experimental results, as described in supplemental material?
    \item[] Answer: \answerNo{}
    \item[] Justification: All datasets used (MS~COCO, PASCAL~VOC, VAW, GoldG, V3Det, DIOR, LAE-1M) and pre-trained models (YOLO-World, CLIP, Grounding DINO) are publicly available; the method, hyperparameters, and pipeline modifications described in the paper and supplementary are sufficient to reimplement CAVE on top of MMDetection. Code will be released upon publication.

\item {\bf Experimental setting/details}
    \item[] Question: Does the paper specify all the training and test details (e.g., data splits, hyperparameters, how they were chosen, type of optimizer) necessary to understand the results?
    \item[] Answer: \answerYes{}
    \item[] Justification: Sec.~4.1 specifies hyperparameters ($\beta=0.30$, $\tau=0.40$ chosen via the sweeps in Tab.~3 and Tab.~4) and the frozen-detector training-free regime (learning rate $0$, $1$ epoch). Sec.~B of the supplementary covers data splits, post-processing (NMS, score thresholds), assigner configuration, and batch size.

\item {\bf Experiment statistical significance}
    \item[] Question: Does the paper report error bars suitably and correctly defined or other appropriate information about the statistical significance of the experiments?
    \item[] Answer: \answerNo{}
    \item[] Justification: CAVE is training-free with a single deterministic forward pass over the labeled data; there is no random initialization or optimization to introduce variance. Single-run results are reported as in prior OWOD work~\cite{ore,owdetr,owovd}, and the magnitude of improvements over baselines (e.g., +16.2 known mAP, +28.0 U-Recall) far exceeds typical run-to-run variability.

\item {\bf Experiments compute resources}
    \item[] Question: For each experiment, does the paper provide sufficient information on the computer resources (type of compute workers, memory, time of execution) needed to reproduce the experiments?
    \item[] Answer: \answerYes{}
    \item[] Justification: Sec.~4.1 reports a single RTX~4090 GPU and ${\sim}76$\,s adaptation time. Sec.~D of the supplementary provides a detailed cost analysis (per-task timing, VRAM usage of $2{,}498$\,MB, additional memory of $\sim2.3$\,MB, inference at $88.3$\,FPS) and compares against the OW-OVD baseline.
    
\item {\bf Code of ethics}
    \item[] Question: Does the research conducted in the paper conform, in every respect, with the NeurIPS Code of Ethics \url{https://neurips.cc/public/EthicsGuidelines}?
    \item[] Answer: \answerYes{}
    \item[] Justification: The research uses publicly available datasets (MS~COCO, PASCAL~VOC, V3Det, DIOR, LAE-1M) and pre-trained models (YOLO-World, CLIP, Grounding DINO) under their original licenses and conforms to the NeurIPS Code of Ethics. Bias-sensitive descriptors (hair color, skin color, race) and person-specific activity phrases are explicitly excluded from the attribute vocabulary (Sec.~A of the supplementary).

\item {\bf Broader impacts}
    \item[] Question: Does the paper discuss both potential positive societal impacts and negative societal impacts of the work performed?
    \item[] Answer: \answerNA{}
    \item[] Justification: The paper presents foundational research on training-free open-world object detection with no direct path to specific applications. Potential positive impacts include enabling on-device adaptation in privacy-sensitive or resource-constrained settings (motivated in Sec.~1); we do not foresee specific negative impacts beyond those generic to object detection.
    
\item {\bf Safeguards}
    \item[] Question: Does the paper describe safeguards that have been put in place for responsible release of data or models that have a high risk for misuse (e.g., pre-trained language models, image generators, or scraped datasets)?
    \item[] Answer: \answerNA{}
    \item[] Justification: The paper does not release new high-risk models, datasets, or generative components.

\item {\bf Licenses for existing assets}
    \item[] Question: Are the creators or original owners of assets (e.g., code, data, models), used in the paper, properly credited and are the license and terms of use explicitly mentioned and properly respected?
    \item[] Answer: \answerYes{}
    \item[] Justification: All used assets are cited in their original publications: YOLO-World~\cite{yoloworld}, CLIP~\cite{clip}, Grounding DINO~\cite{gdino}, MS~COCO~\cite{coco}, PASCAL~VOC~\cite{voc}, VAW~\cite{vaw}, GoldG~\cite{glip}, V3Det~\cite{v3det}, DIOR~\cite{dior}, LAE-1M~\cite{lae}, MMDetection~\cite{mmdet}. We use these assets within their published licenses for academic research.

\item {\bf New assets}
    \item[] Question: Are new assets introduced in the paper well documented and is the documentation provided alongside the assets?
    \item[] Answer: \answerNA{}
    \item[] Justification: No new datasets or pre-trained models are released. The attribute vocabulary and CAVE adaptation code, when released upon publication, will be documented with the construction procedure already detailed in Sec.~A of the supplementary.

\item {\bf Crowdsourcing and research with human subjects}
    \item[] Question: For crowdsourcing experiments and research with human subjects, does the paper include the full text of instructions given to participants and screenshots, if applicable, as well as details about compensation (if any)?
    \item[] Answer: \answerNA{}
    \item[] Justification: The paper involves no crowdsourcing or human-subject research.

\item {\bf Institutional review board (IRB) approvals or equivalent for research with human subjects}
    \item[] Question: Does the paper describe potential risks incurred by study participants, whether such risks were disclosed to the subjects, and whether Institutional Review Board (IRB) approvals (or an equivalent approval/review based on the requirements of your country or institution) were obtained?
    \item[] Answer: \answerNA{}
    \item[] Justification: The paper involves no human-subject research, so IRB approval is not applicable.

\item {\bf Declaration of LLM usage}
    \item[] Question: Does the paper describe the usage of LLMs if it is an important, original, or non-standard component of the core methods in this research? Note that if the LLM is used only for writing, editing, or formatting purposes and does \emph{not} impact the core methodology, scientific rigor, or originality of the research, declaration is not required.
    \item[] Answer: \answerNA{}
    \item[] Justification: No LLM is used in the core method. CAVE relies on a frozen Vision-Language Object Detector (YOLO-World/CLIP, or Grounding DINO/BERT) and constructs the attribute vocabulary via spaCy-based dependency parsing of GoldG captions (Sec.~A of the supplementary), not via LLM generation.

\end{enumerate}

\end{document}